\documentclass[a4paper,fleqn]{cas-sc}

\usepackage[numbers]{natbib}
\usepackage{longtable}
\usepackage{tabularx}
\usepackage{subcaption}
\usepackage{listings}
\usepackage{lineno}
\usepackage[section]{placeins}

\newcommand{\doi}[1]{\url{https://doi.org/#1}}

\begin{document}
\let\WriteBookmarks\relax
\def\floatpagepagefraction{1}
\def\textpagefraction{.001}

\shorttitle{Neuro-Symbolic BIM Element Selection}
\shortauthors{Hsieh et al.}

\title[mode=title]{Neuro-Symbolic AI-Augmented BIM Framework for View-Conditioned Element Selection}

\author[1,3,4]{Meng-Ju Hsieh}[orcid=0009-0008-3183-1495]
\ead{M.J.Hsieh@tudelft.nl}
\author[1,2]{Suhyung Jang}[orcid=0000-0001-8289-0657]
\cormark[1]
\ead{suhyung.jang@tum.de}
\author[1,2]{Sylvain Hellin}[orcid=0009-0009-9782-5853]
\ead{sylvain.hellin@tum.de}
\author[3]{Pei-Yu Wu}[orcid=0000-0002-2178-5391]
\ead{P.Y.Wu@tudelft.nl}
\author[1,2]{Andr{\'e} Borrmann}[orcid=0000-0003-2088-7254]
\ead{andre.borrmann@tum.de}
\cortext[1]{Corresponding author}
\affiliation[1]{organization={Chair of Computing in Civil and Building Engineering},
  addressline={Technical University of Munich, Arcisstrasse 21},
  postcode={80333}, city={Munich}, country={Germany}}
\affiliation[2]{organization={TUM Georg Nemetschek Institute},
  addressline={Technical University of Munich, Arcisstrasse 21},
  postcode={80333}, city={Munich}, country={Germany}}
\affiliation[3]{organization={Department of Architectural Engineering and Technology, Faculty of Architecture and the Built Environment},
  addressline={Delft University of Technology, Julianalaan 134},
  postcode={2628 BL}, city={Delft}, country={The Netherlands}}

\affiliation[4]{organization={Department of Software Technology, Faculty of Electrical Engineering, Mathematics and Computer Science},
  addressline={Delft University of Technology, Van Mourik Broekmanweg 6},
  postcode={2628 XE}, city={Delft}, country={The Netherlands}}

\begin{abstract}
Building information modeling (BIM) system users refer to building objects through viewports, whereas artificial intelligence (AI) agents operate on BIM data structures.
This egocentric-referential and allocentric-context mismatch remains unresolved in interactive element selection, a fundamental step in agent-augmented BIM authoring.
We propose the ReferBIM framework, a neuro-symbolic framework for view-conditioned element selection combining (1) large language model (LLM)-based semantic parsing, (2) view-conditioned scene graph (VCSG)-based symbolic candidate formation, (3) vision-language model (VLM)-based visual assessment, and (4) grammatical-number-aware selection and abstention.
We also introduce ifc-bench-VG, a 1,000-referring expression visual-grounding benchmark covering 15 BIM models.
Evaluated with the Qwen3-VL series, the ReferBIM framework achieves 83.0\% exact selection accuracy after calibration and outperforms native VLM grounding by 17.0-23.8 percentage points without calibration.
It reduces latency by 74.8\% and abstains on 94 of 96 zero-target references.
This demonstrates that neuro-symbolic composition can bridge human referential intent and BIM-linked identities with a local 4B VLM.
\end{abstract}


\maketitle

\section{Introduction}
\label{ch:intro}

Interaction between computer and designer through digital design authoring tools has evolved from early visions of interactive computing \cite{Engelbart1962} and graphical interaction in Ivan Sutherland's Sketchpad \cite{Sutherland1963}, through computer-aided design (CAD) and early building-description systems \cite{Eastman1976}, toward agentic authoring environments in which artificial intelligence (AI) agents augment digital design workflows \cite{Jang2024}.
Growing research has explored agent-augmented building information modeling (BIM) tasks such as BIM querying \cite{Zheng2023}, design authoring \cite{Du2026}, design detailing \cite{Jang2024,JangLee2023InteractiveDesign}, and system operation \cite{Deng2027BIMgent}.
With the natural-language and visual-understanding capabilities of recent AI agents, these agents are increasingly expected to directly inspect BIM data and perform user-requested tasks \cite{Hellin2026ifcbench}.
In such language-mediated interaction, however, requests are often object-specific, such as property retrieval, checking, modification, or deletion, so the agent must first resolve which building objects the user is referring to before executing the requested operation \cite{Lee2024GeneralLLM-BIM}. In a user evaluation of NADIA-S, architects reported unintended command executions and requested clearer feedback to verify and revise AI-generated changes \cite{Jang2025NADIASTAM}. 
For an object-specific request, one way to provide such feedback is to show which elements the agent has identified. Identifying those elements requires the agent to interpret the referential context through which the user identifies the target.

\begin{figure}[pos=tp]
\centering
\includegraphics[width=\textwidth,height=0.74\textheight,keepaspectratio]{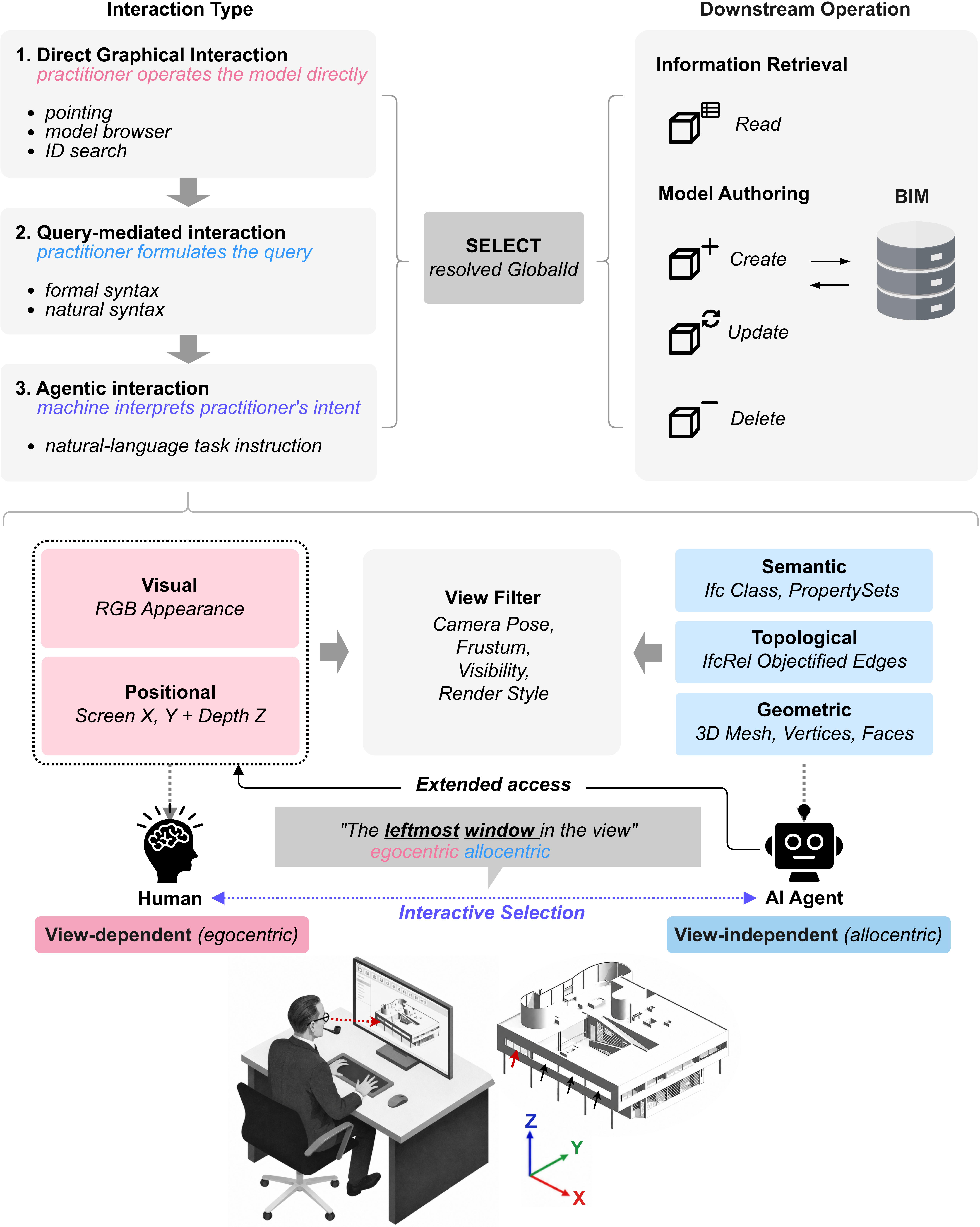}
\caption{BIM interaction types, downstream operations, and the egocentric-allocentric context mismatch. Every interaction type resolves the target GlobalId (SELECT) before a downstream operation, including information retrieval and model authoring. This work extends the AI agent's access from view-independent model information to the view-dependent information of the user's viewport.}
\label{fig:intro:access-asymmetry}
\end{figure}

The Industry Foundation Classes (IFC) schema provides a standardized representation for BIM information exchange \cite{ISO2024IFC} through entities and relationships that organize model information \cite{Borrmann2018}.
Current agentic BIM systems mainly access such an allocentric data structure through BIM-specific query functions \cite{Guo2025}, hierarchical element indexes coupled with spatial queries \cite{Li2025}, or authoring application programming interfaces (APIs) \cite{Dong2025}.
Drawing on the distinction between egocentric and allocentric spatial frames in spatial-cognition research \cite{Coughlan2018}, BIM interaction can involve references that combine cues from both frames.
For example, ``the leftmost window in the view'' combines the model-derived class ``window'' (\texttt{IfcWindow}) with the viewport-derived cue ``leftmost in the view''.
At the information level, the IFC element denoted by ``leftmost'' can change with the active camera and is therefore view-dependent, whereas the element class is recorded in the IFC model and remains view-independent.
Resolving such a combined reference requires both the active viewport and the BIM model.
Because these contexts remain disconnected during reference resolution, existing systems exhibit a contextual mismatch between the user's viewport-based referential context and the agent's allocentric BIM context (Figure~\ref{fig:intro:access-asymmetry}).

Resolving viewport-based references requires visual grounding, a modern computer vision task that links referring expressions to objects or regions in 2D images and 3D scenes \cite{Guo2026VGSurvey}.
In 3D scenes, spatial relations help resolve the referred object \cite{Hsu2023}.
Existing 3D visual grounding (3DVG) benchmarks evaluate predictions against annotated scene instances \cite{Achlioptas2020} or 3D bounding boxes \cite{Chen2020ScanRefer}.
In BIM authoring, however, the grounded building object must be resolved to its corresponding IFC element because downstream operations act on model identifiers rather than image regions or scene-native object identifiers (IDs).
In IFC, the element's \texttt{GlobalId} provides the authoritative identifier for those operations.
Applying visual grounding to BIM therefore requires a task definition that represents the correct answer as a set of zero, one, or multiple \texttt{GlobalId}s and preserves their link to IFC element identity.

However, identifying the intended IFC elements remains challenging when multiple building objects share similar properties and relations while appearing alike in the active viewport.
Several elements may therefore appear to be plausible candidates, even though only some or none of them may satisfy the complete reference.
A reference may also denote no corresponding IFC element in the active viewport, resulting in a zero-target reference.
Distinguishing these cases requires checking whether each candidate satisfies the complete reference, yet a vision-language model (VLM) may affirm a candidate based on visual plausibility alone.
Such false affirmations constitute a task-specific form of visual hallucination \cite{Li2023ObjectHallucination} and may occur with high confidence \cite{Whitehead2022ReliableVQA}.
Visual grounding in BIM usage is therefore not solely a perception problem.
Despite the importance of reliable reference resolution for human-agent interaction, none of the reviewed BIM agents or visual-grounding methods combines egocentric cues and allocentric information to identify which BIM elements the user is referring to.

This study formalizes view-conditioned BIM element selection as the task of resolving a referring expression to a set of zero, one, or multiple IFC \texttt{GlobalId}s given the active viewport and the IFC model, with the option to abstain when the evidence is insufficient. To address this task, we introduce the ReferBIM framework, a training-free neuro-symbolic framework that parses the reference, uses a view-conditioned scene graph to identify candidate IFC elements, and visually assesses those candidates before deciding whether to return a selection or abstain (Section~\ref{ch:methodology}). To evaluate the ReferBIM framework, we also introduce ifc-bench-VG, a benchmark of 1,000 referring expressions across 15 IFC models that supports evaluation of target-set accuracy and abstention and allows errors to be traced to individual stages of the framework (Section~\ref{ch:setup}).

The remainder of this paper is organized as follows.
Section~\ref{ch:related} reviews the literature.
Section~\ref{ch:methodology} presents the ReferBIM framework, and Section~\ref{ch:setup} introduces ifc-bench-VG.
Section~\ref{ch:validation} defines two experiments on this benchmark: a calibration-free comparison of selection performance and latency with neural-only and symbolic-only grounding, and a calibrated evaluation of selection and abstention across zero-, single-, and multi-target references and held-out, model-disjoint source models.
Section~\ref{ch:results} reports the results, Section~\ref{ch:discussion} discusses their implications and limitations, and Section~\ref{ch:conclusion} concludes the paper.

\section{Background}
\label{ch:related}

View-conditioned BIM element selection positions at the intersection of BIM interaction, visual grounding, and neuro-symbolic reasoning.
We first examine how graphical, query-mediated, and agentic interfaces identify IFC elements (Section~\ref{sec:related:nlp-bim}), then review visual-grounding methods that connect language to visual targets (Section~\ref{sec:related:3dvg}) and neuro-symbolic approaches that combine executable constraints with learned visual assessment, together with the distinction between target cardinality and abstention (Section~\ref{sec:related:nesy-abstention}).

\subsection{BIM interaction paradigms}
\label{sec:related:nlp-bim}

BIM authoring operations can be described in terms of create, read, update, and delete (CRUD). Before an operation can be executed, the user must specify its intended targets: existing elements for retrieval, modification, or deletion, or new elements and their placement context for creation. BIM authoring systems therefore support diverse interaction methods for specifying these targets.
In direct graphical interaction, users navigate and interact directly with 2D or 3D design artifacts through the interface \cite{Mehrbod2019}.
In query-mediated interaction, the user specifies selection conditions through a formal query \cite{MazairacBeetz2013}, a visual-programming interface \cite{Preidel2017}, or a natural-language query \cite{Locatelli2021,Yin2023a}, and the system executes those conditions against the model.
In agentic interaction, the user provides a task-level instruction, while an AI agent interprets the intended target and operation and invokes the corresponding software tools for information retrieval \cite{Hellin2026ifcbench} or model authoring \cite{Du2026}.

Direct graphical and query-mediated interactions differ in how users specify target elements.
Direct graphical interaction requires users to identify the target directly in the displayed design artifact.
Immersive BIM interfaces map controller- or gaze-selected objects to Revit ElementIDs \cite{Du2018ZeroLatency} and combine egocentric inspection with property-driven filtering \cite{JohanssonRoupe2024}.
In direct graphical interaction, the rendered viewport provides the user with egocentric, view-dependent perceptual information such as appearance, projected position, visibility, and depth.
The interface then maps the user's selection to its model identifier without requiring the user to access the underlying BIM data structure.
Query-mediated systems instead express the target as executable conditions.
Formal query languages such as BIMQL \cite{MazairacBeetz2013}, topological XQuery predicates \cite{Nepal2012SpatialBIM}, and QL4BIM \cite{DaumBorrmann2014} select or update model elements through schema-level and spatial conditions.
Other systems offer visual programming interfaces \cite{Preidel2017} or natural-language interfaces that map user requests to an IFC schema graph \cite{Lin2016}, predefined query categories \cite{Wang2022Transfer}, or BIMQL expressions \cite{Yin2023a}.
BIMS-GPT similarly generates structured database queries and links the retrieved records to a 3D view \cite{Zheng2023}.
In these systems, executable queries access allocentric, view-independent model information such as element classes, properties, relations, coordinates, and geometry.
The target is computed from these encoded conditions without interpreting the rendered viewport.
However, neither interaction type combines view-dependent evidence from the active viewport with view-independent model information for system-side reference resolution.
The system therefore cannot determine which IFC element an egocentric expression such as ``in the middle'' denotes in the user's current viewport.

Agentic interaction further transfers request interpretation and operation execution to the system.
Agentic BIM systems apply this delegation to both downstream BIM functions.
For information retrieval, Guo et al. \cite{Guo2025} map interpreted requests to BIM-specific library functions.
Li et al. \cite{Li2025} combine a hierarchical element index with element geometry to answer spatial questions, while Hellin et al. \cite{Hellin2026ifcbench} use an agent to write and execute code iteratively as it discovers the structure of a loaded IFC model.
For model authoring, NADIA augments a BIM authoring tool using an LLM to generate and refine design details \cite{Jang2024}.
Text2BIM translates design requirements into executable code and checks the generated BIM against rules \cite{Du2026}, while Dong et al. \cite{Dong2025} coordinate agents that invoke Revit functions to create model elements and perform design-coordination tasks.
Among the reviewed agentic systems, MCP4IFC spans both downstream functions through tools for querying, editing, and generating IFC data \cite{Nithyanantham2025MCP4IFC}.
BIMgent generates interface actions from text descriptions or floor-plan inputs through multimodal computer-use agents \cite{Deng2027BIMgent}. However, observing the interface for tool operation does not itself resolve a user's reference to building elements in the active viewport.
Table~\ref{tab:related:bim-interaction-studies} summarizes the reported functions, source data, and context use of the reviewed systems.

\begin{table}[pos=htbp]
\centering
\caption{Comparison of BIM interaction studies.}
\label{tab:related:bim-interaction-studies}
\scriptsize
\setlength{\tabcolsep}{1.8pt}
\renewcommand{\arraystretch}{1.05}
\begin{tabularx}{\textwidth}{
    >{\raggedright\arraybackslash}p{1.45cm}
l
    >{\centering\arraybackslash}p{1.15cm}
    >{\centering\arraybackslash}p{1.05cm}
    >{\centering\arraybackslash}p{0.85cm}
    >{\centering\arraybackslash}p{0.85cm}
    >{\raggedright\arraybackslash}X
}
\toprule
\multirow{2}{1.45cm}{Interaction type} &
\multirow{2}{*}{Reference} &
\multicolumn{2}{c}{BIM function} &
\multicolumn{2}{c}{Context} &
\multirow{2}{*}{Source data} \\
\cmidrule(lr){3-4}\cmidrule(lr){5-6}
& &
\shortstack{Information\\retrieval} &
\shortstack{Model\\authoring} &
\shortstack{Ego-\\centric} &
\shortstack{Allo-\\centric} & \\
\midrule

\multirow{3}{1.45cm}{Direct graphical}
& Mehrbod et al. (2019) \cite{Mehrbod2019}
& \checkmark & - & \checkmark & \checkmark
& 2D paper drawings, 2D PDFs, and 3D BIM models \\

& Du et al. (2018) \cite{Du2018ZeroLatency}
& \checkmark & - & \checkmark & \checkmark
& BIM object geometry, materials, ElementIDs, and active VR views \\

& Johansson and Roup{\'{e}} (2024) \cite{JohanssonRoupe2024}
& \checkmark & - & \checkmark & \checkmark
& IFC geometry, properties, relations, and immersive VR views \\
\midrule

\multirow{11}{1.45cm}{Query-mediated}
& Nepal et al. (2012) \cite{Nepal2012SpatialBIM}
& \checkmark & - & - & \checkmark
& ifcXML, 2D spatial data, and topological predicates \\

& Preidel et al. (2017) \cite{Preidel2017}
& \checkmark & - & - & \checkmark
& IFC geometry, semantics, and relations \\

& Daum and Borrmann (2014) \cite{DaumBorrmann2014}
& \checkmark & - & - & \checkmark
& IFC boundary-representation geometry and topology \\

& Lin et al. (2016) \cite{Lin2016}
& \checkmark & - & - & \checkmark
& IFC models, IFD terminology, and MongoDB records \\

& Wang et al. (2022a) \cite{Wang2022NLP}
& \checkmark & - & - & \checkmark
& IFC models and natural-language queries \\

& Wang et al. (2022b) \cite{Wang2022Transfer}
& \checkmark & - & - & -
& Text-only query corpus and predefined categories, without project-model input \\

& Yin et al. (2023) \cite{Yin2023a}
& \checkmark & - & - & \checkmark
& BIM-NLQ corpus and IFC schema ontology \\

& Reynaud et al. (2023) \cite{Reynaud2023}
& \checkmark & - & - & \checkmark
& Natural-language queries, BIM ontology, and knowledge-base entities \\

& Zheng and Fischer (2023) \cite{Zheng2023}
& \checkmark & - & - & \checkmark
& Natural-language queries and BIM database records \\

& Khan et al. (2026) \cite{Khan2026VRBIM}
& \checkmark & - & - & \checkmark
& Natural-language queries, BIM metadata, and VR object IDs \\

& Mazairac and Beetz (2013) \cite{MazairacBeetz2013}
& \checkmark & \checkmark & - & \checkmark
& IFC model instances on BIMserver \\
\midrule

\multirow{8}{1.45cm}{Agentic}
& Guo et al. (2025) \cite{Guo2025}
& \checkmark & - & - & \checkmark
& Natural-language queries and Revit C\# API functions \\

& Li et al. (2025a) \cite{Li2025}
& \checkmark & - & - & \checkmark
& IFC geometry and two-level element index \\

& Hellin et al. (2026) \cite{Hellin2026ifcbench}
& \checkmark & - & - & \checkmark
& IFC models and code-execution feedback \\

& Jang et al. (2024) \cite{Jang2024}
& - & \checkmark & - & \checkmark
& Natural-language wall requirements and BIM authoring API \\

& Du et al. (2026) \cite{Du2026}
& - & \checkmark & - & \checkmark
& Natural-language design requirements, BIM API, and rule checks \\

& Dong et al. (2025) \cite{Dong2025}
& - & \checkmark & - & \checkmark
& Natural-language prompts and Revit API functions \\

& Deng et al. (2027) \cite{Deng2027BIMgent}
& - & \checkmark & - & -
& Text descriptions or floor plans, GUI screenshots, and software documentation \\

& Nithyanantham et al. (2025) \cite{Nithyanantham2025MCP4IFC}
& \checkmark & \checkmark & - & \checkmark
& IFC models, MCP tools, and API documentation \\
\bottomrule
\end{tabularx}
\end{table}

Across these interaction paradigms, none of the reviewed systems combines active-viewport evidence (i.e., egocentric context) with model-derived information (i.e., allocentric data) for reference resolution,in direct graphical interaction, the user identifies the target. This capability is needed to resolve references such as ``the leftmost window in the view'', which combine a viewport-relative position with a model-defined element class. Without it, agents cannot reliably translate what users refer to in the current view into the model identifiers required for downstream BIM operations.

\subsection{Visual grounding for BIM element selection}
\label{sec:related:3dvg}

\begin{figure}[pos=htbp]
\centering
\includegraphics[width=0.48\textwidth]{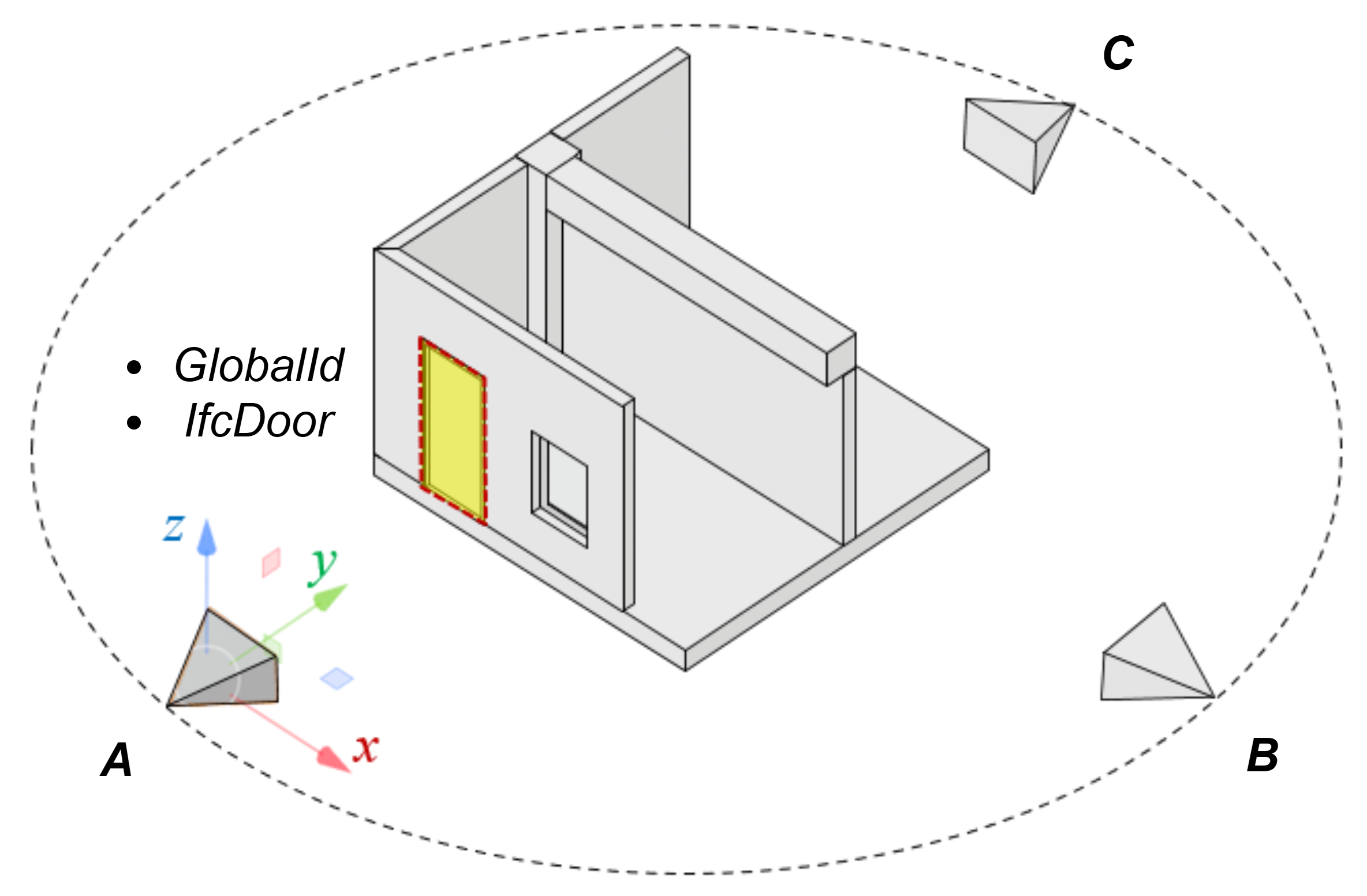}
\caption{View-dependent references to one IFC door. A. ``the door in front of that wall'' B. ``the door to the left of that wall'' C. ``the door behind that wall''}
\label{fig:related:viewdependence}
\end{figure}

3D visual grounding matches a natural-language expression to one or more objects in a reconstructed scene.
Task-trained methods learn this correspondence from paired scene, expression, and target annotations because the geometry and instance labels of a reconstructed scene do not specify which object a user intends to denote.
ReferIt3D formulates instance disambiguation among same-class distractors and distinguishes view-dependent from view-independent expressions \cite{Achlioptas2020}.
NS3D parses referring expressions into executable programs and learns the object and relation representations used by those programs from SR3D target annotations \cite{Hsu2023}.
ScanRefer instead predicts the 3D bounding box corresponding to a free-form description in a reconstructed point-cloud scene \cite{Chen2020ScanRefer}.
Multi3DRefer extends the answer from one object to zero, one, or multiple scene instances \cite{Zhang2023Multi3DRefer}.
Camera-conditioned methods additionally align the expression and target with a particular observation view, such as a single color-and-depth frame \cite{LiuH2021ReferRGBD} or a monocular image \cite{Zhan2024Mono3DVG}.
Together, these task-trained approaches use labeled corpora ranging from 38,495 to 83,572 reference-target pairs (Table~\ref{tab:related:3dvg-supervision}).
The corpora combine human annotation, template generation, or language-model generation with manual verification, but all require paired targets for task-specific training and evaluation.
They establish that view-dependent expressions can be resolved from an observation view, while also showing the supervision required to learn that correspondence.
In BIM, the corresponding IFC element instance retains its GlobalId even as the spatial expression that identifies it changes with the camera (Figure~\ref{fig:related:viewdependence}).

Training-free methods reduce the need to fit a grounding model on these task-specific pairs.
Visual Programming translates a reference into view-independent, view-dependent, and functional operations and executes the resulting program over detected scene objects \cite{YuanZ2024VisProg}.
SeeGround renders query-relevant views and asks a pretrained VLM to identify the referred scene object \cite{LiR2025SeeGround}.
SORT3D combines open-vocabulary object filtering with explicit spatial operators and requires one in-context example rather than annotated 3D training data \cite{Zantout2025}.
Although these methods do not require ground-truth answers during inference, Visual Programming \cite{YuanZ2024VisProg} and SeeGround \cite{LiR2025SeeGround} evaluate their predictions against labeled reference-target pairs from ScanRefer and Nr3D.
They also inherit candidate objects, boxes, masks, or scene identifiers from the preceding scene-processing pipeline.
Training-free inference therefore removes task-specific parameter fitting, not the need to define candidate identity or annotate answers for evaluation.
Recent VLMs also expose native two-dimensional grounding interfaces that return point or bounding-box coordinates directly on an unmarked image.
Qwen3-VL, for example, supports such grounding in a relative image-coordinate frame, allowing an unmarked viewport to be used as the neural-only native condition evaluated in Experiment~I \cite{Bai2025Qwen3VL}.

BIM changes the starting point of the grounding problem.
An IFC model represents element instances through entity classes and records their attributes, relationships, properties, geometry, and unique GlobalIds \cite{ISO2024IFC}.
BIMQL can retrieve IFC elements by their \texttt{GlobalId}s \cite{MazairacBeetz2013}, while QL4BIM evaluates metric, directional, and topological filter expressions over model geometry \cite{DaumBorrmann2014}.
These capabilities allow a system to identify candidate IFC elements and compute view-independent constraints without learning candidate identity from a 3D language corpus.
Ying et al. establish an important precedent by ray tracing rendered image pixels to the class and instance ID of each physical BIM object \cite{YingSacksDegani2023}.
Rendered BIM pixels can therefore remain linked to IFC elements while producing depth, semantic, and instance annotations.
The active viewport can then provide the view-dependent evidence needed to distinguish these candidates.
For example, an executable class constraint can first restrict the candidates to visible columns, after which marked rendering, as in Set-of-Mark (SoM) prompting \cite{Yang2023}, can identify which retained column is in the middle of the active viewport.
This structured starting point creates an opportunity to use pretrained models, whose large-scale language and image pretraining provides transferable lexical and visual representations \cite{Radford2021CLIP}, without task-specific model training.
Configuration, calibration, and evaluation still require referring expressions linked to ground-truth GlobalId sets.

Linking rendered pixels to IFC elements does not, however, establish how to select those elements from a referring expression.
Ying et al. generate annotations from known IFC elements, whereas interactive selection must infer the complete GlobalId set denoted by a referring expression in the active viewport.
The output must also represent zero, one, or multiple element instances and must not force a plausible selection when the model and viewport do not identify a valid target.
Among the reviewed studies, no benchmark jointly evaluates language-conditioned GlobalId selection, flexible target cardinality, and abstention.
These requirements motivate the neuro-symbolic grounding and calibrated abstention mechanisms reviewed next.

\begin{table}[pos=htbp]
\centering
\caption{Comparison of representative 3D visual grounding methods.}
\label{tab:related:3dvg-supervision}
\scriptsize
\setlength{\tabcolsep}{2.5pt}
\renewcommand{\arraystretch}{1.08}

\begin{tabularx}{\textwidth}{
    @{}
    >{\raggedright\arraybackslash}p{1.55cm}
    >{\raggedright\arraybackslash}p{1.75cm}
    l
    >{\raggedright\arraybackslash}p{1.65cm}
    >{\centering\arraybackslash}p{1.35cm}
    >{\raggedright\arraybackslash}X
    @{}
}
\toprule
Learning regime &
Method &
Reference &
Labeled corpus &
Corpus size &
Reported result \\
\midrule

\multirow{6}{1.55cm}{Task-trained}
& ReferIt3DNet
& Achlioptas et al. (2020) \cite{Achlioptas2020}
& \begin{tabular}[t]{@{}l@{}}
    Nr3D\\
    Sr3D
  \end{tabular}
& \begin{tabular}[t]{@{}r@{}}
    41,503\\
    83,572
  \end{tabular}
& Nr3D accuracy = 35.6\% \\

& NS3D
& Hsu et al. (2023) \cite{Hsu2023}
& SR3D
& 83,572
& Overall accuracy = 62.7\% \\

& ScanRefer
& Chen et al. (2020) \cite{Chen2020ScanRefer}
& ScanRefer
& 51,583
& Test Acc@0.5 = 26.69\% \\

& Refer-it-in-RGBD
& Liu et al. (2021) \cite{LiuH2021ReferRGBD}
& SUNRefer
& 38,495
& Acc@0.5 = 35.9\% \\

& Mono3DVG
& Zhan et al. (2024) \cite{Zhan2024Mono3DVG}
& Mono3DRefer
& 41,140
& Acc@0.5 = 44.25\% \\

& M3DRef-CLIP
& Zhang et al. (2023) \cite{Zhang2023Multi3DRefer}
& Multi3DRefer
& 61,926
& Predicted-box F1@0.5 = 38.4\% \\
\midrule

\multirow{2}{1.55cm}{Training-free}
& Visual Programming
& Yuan et al. (2024) \cite{YuanZ2024VisProg}
& \begin{tabular}[t]{@{}l@{}}
    ScanRefer\\
    Nr3D
  \end{tabular}
& \begin{tabular}[t]{@{}r@{}}
    51,583\\
    41,503
  \end{tabular}
& ScanRefer Val. Acc@0.5 = 32.7\% \\

& SeeGround
& Li et al. (2025b) \cite{LiR2025SeeGround}
& \begin{tabular}[t]{@{}l@{}}
    ScanRefer\\
    Nr3D
  \end{tabular}
& \begin{tabular}[t]{@{}r@{}}
    51,583\\
    41,503
  \end{tabular}
& Nr3D Val. overall accuracy = 46.1\% \\
\bottomrule
\end{tabularx}

\par\vspace{2pt}
\begin{minipage}{0.92\textwidth}
\raggedright
\scriptsize
Reused corpus sizes follow Achlioptas et al. \cite{Achlioptas2020} for Nr3D/Sr3D and Chen et al. \cite{Chen2020ScanRefer} for ScanRefer.
\end{minipage}
\end{table}

\subsection{Neuro-symbolic grounding for selection and abstention}
\label{sec:related:nesy-abstention}

Recovering the complete target set requires distinguishing all matching instances from distractors, which can be challenging for VLMs when multiple candidates are present. Campbell et al. \cite{Campbell2024Binding} report declining performance as object counts increase in conjunctive visual search, while Alghisi et al. \cite{Alghisi2025Counting} show that counting performance is sensitive to object count, spatial arrangement, and distractors. VLMs can also return unsupported predictions. Jin et al. \cite{Jin2026KnowDRREC} found that many models continued to predict the original bounding box after a change to the referring expression invalidated the target. In embodied question answering, Wu et al. \cite{Wu2026Abstention} found that GPT-5 abstained in only 69.62\% of cases requiring abstention, even when explicitly instructed to do so.

For BIM element selection, two situations can lead to no element being selected. A reference may denote no element in the active viewport, or the system may lack sufficient evidence to identify which elements it denotes. The first is a zero-target case. More generally, the ground-truth set may contain zero, one, or multiple elements, as represented in Multi3DRefer \cite{Zhang2023Multi3DRefer}. The second concerns abstention, which can occur at any target cardinality. Selective prediction allows a system to abstain based on its confidence or selection score \cite{Whitehead2022ReliableVQA}.

These findings motivate exploring neuro-symbolic reasoning, which combines executable constraints with learned perception \cite{GarcezLamb2023}. In BIM querying, Reynaud et al. \cite{Reynaud2023} combine neural parsing with symbolic SPARQL query execution over a BIM knowledge base. Their approach grounds query terms to model and ontology entities but does not condition target selection on a rendered viewport. Prior visual-grounding methods partially separate structured reasoning from learned perception, as in NS3D \cite{Hsu2023}. NAVER similarly applies probabilistic logic to detected objects before visually validating the selected candidate \cite{Cai2025NAVER}. Both methods structure visual grounding through explicit programs or logic, but neither returns BIM-linked identities.

These precedents suggest a staged approach to BIM element selection. Applied in BIM element selection, a symbolic candidate formation can reduce candidates based on element types and spatial context of BIM. Such reduction in candidates allows a VLM to focus on the remaining view-dependent conditions in the active viewport, and further determine whether the available evidence supports returning the predicted target elements or whether the system should abstain. While this approach is promising, its effectiveness in interpreting BIM context remains insufficiently explored.

\subsection{Research gaps}
\label{sec:related:gaps}

Recent studies have introduced AI agents for BIM querying and authoring \cite{Guo2025,Jang2024,Du2026}. In these interactions, a human expert may describe an element as it appears in the active viewport, while current BIM agents primarily interpret the request using data accessed directly from the model. Visual-grounding research has shown how the observer's viewpoint can help resolve such references \cite{Achlioptas2020,LiuH2021ReferRGBD}. However, two major gaps remain in how such references are resolved and how the resulting selections are evaluated in BIM.

First, how an agent can combine the user's egocentric view with allocentric project information to identify the intended BIM elements remains underexplored. The reviewed BIM agents can query elements by class or storey \cite{Guo2025,Li2025}, while camera-conditioned grounding methods can interpret spatial expressions relative to an observation view \cite{LiuH2021ReferRGBD,Zhan2024Mono3DVG}. Neither line of work establishes how to use both sources of evidence to resolve a single reference to the complete set of BIM elements needed for a downstream operation.

Second, existing evaluations provide limited evidence on the effectiveness of neuro-symbolic grounding for view-conditioned BIM element selection. Visual-grounding benchmarks such as Multi3DRefer cover zero-, single-, and multi-target references in 3D scenes \cite{Zhang2023Multi3DRefer}. However, none of the reviewed benchmarks links these references to the corresponding BIM elements in an active viewport and evaluates both exact selection and abstention. It therefore remains unclear whether narrowing the candidate set before visual assessment improves selection accuracy or reduces latency relative to native VLM grounding, and how reliably the system abstains when the available evidence is insufficient.

To address these gaps, we propose the ReferBIM framework for view-conditioned BIM element selection and evaluate it on ifc-bench-VG to answer the following two research questions:
\begin{enumerate}
    \item To what extent does the neuro-symbolic approach improve selection accuracy and reduce latency relative to baseline approaches?
    \item How reliably does the proposed ReferBIM framework select the exact set of BIM elements across zero-, single-, and multi-target scenarios and abstain when the evidence is insufficient?
\end{enumerate}

\section{ReferBIM framework}
\label{ch:methodology}

The ReferBIM framework addresses the task of view-conditioned BIM element selection. Given a referring expression, an IFC model, and the active viewport, the task is to identify the complete set of BIM elements denoted by the reference in that view. A reference may denote zero, one, or multiple elements. The system returns the selected elements' \texttt{GlobalId}s or abstains when the available evidence is insufficient.

\begin{figure}[pos=p]
\centering
\includegraphics[width=\textwidth,height=0.92\textheight,keepaspectratio]{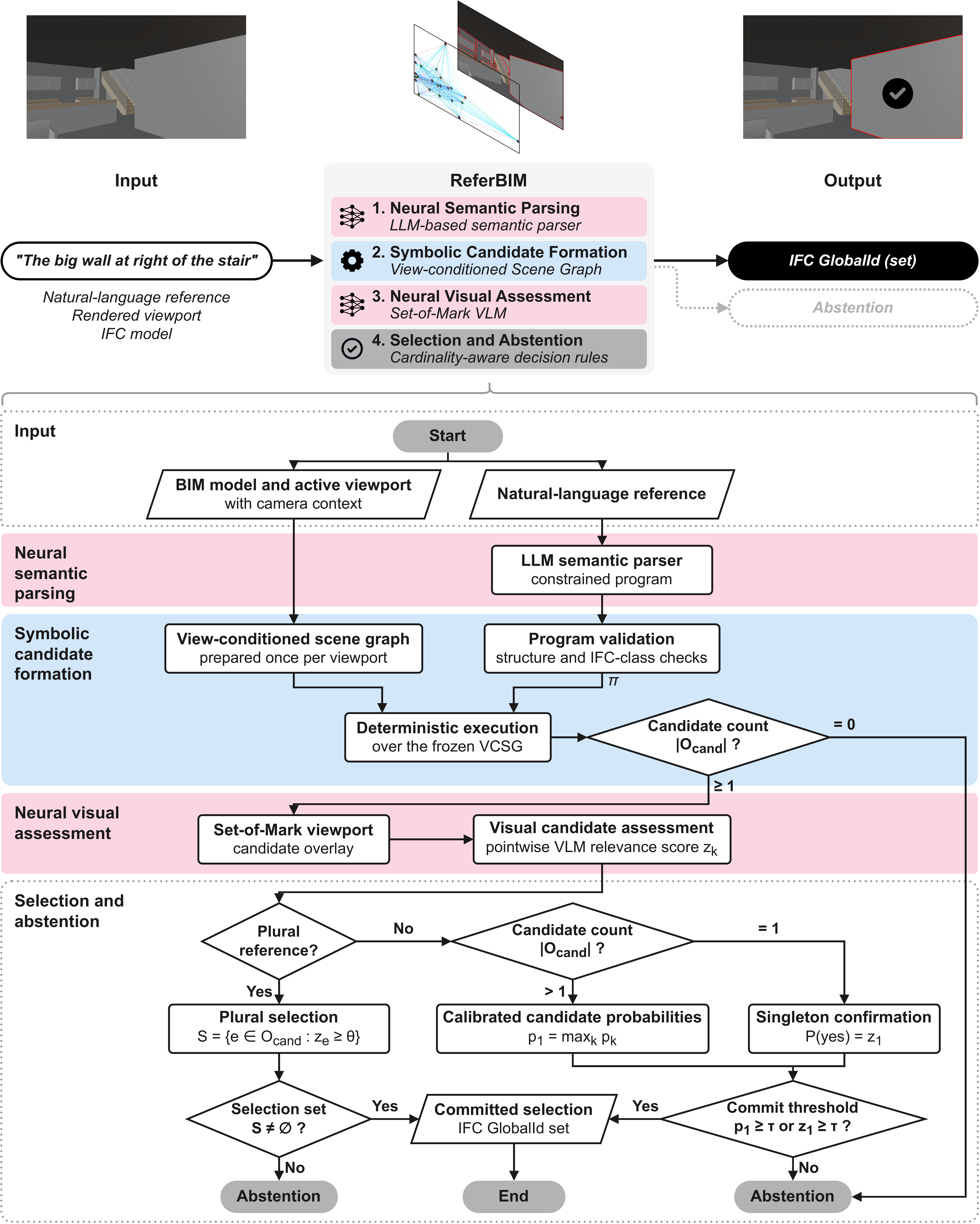}
\caption{The ReferBIM framework. The upper panel summarizes how the four stages map a referring expression and the rendered viewport to an IFC \texttt{GlobalId} set or an abstention. The lower panel details the control flow and decision points of each stage.}
\label{fig:method:framework}
\end{figure}

\begin{figure}[pos=p]
\centering
\includegraphics[width=\textwidth,height=0.90\textheight,keepaspectratio]{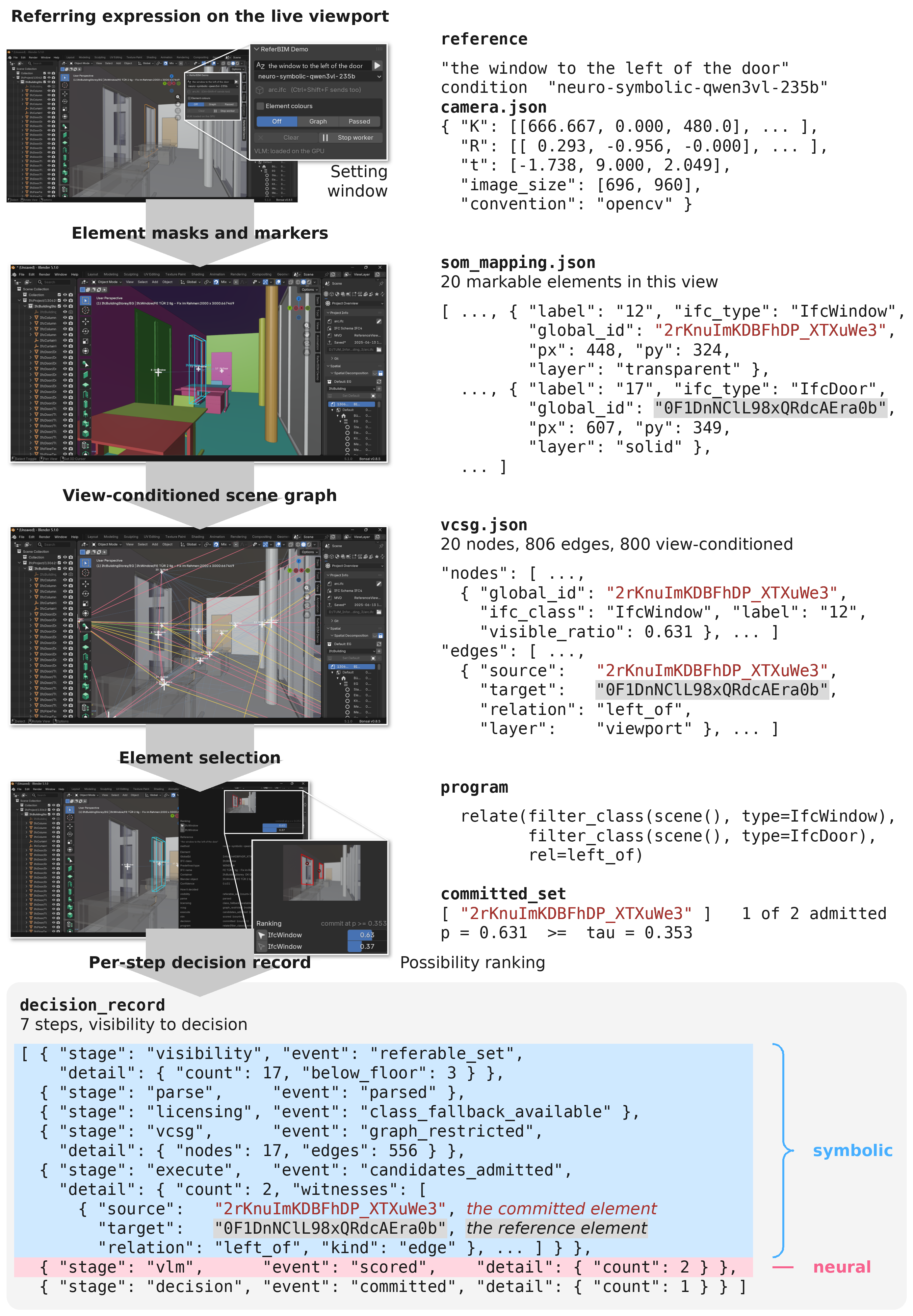}
\caption{Interface and decision record of the ReferBIM framework. One example run in the Blender add-on proceeds from the live viewport through element masks and markers and the view-conditioned scene graph to the committed selection. The right column and the bottom panel show the artifacts and the per-step decision record written at each stage. The run used an earlier development calibration ($\tau=0.353$), and at the reported $\tau=0.249$ (Table~\ref{tab:method:constants}) it commits the same element.}
\label{fig:method:prototype-demo}
\end{figure}

The ReferBIM framework combines symbolic reasoning over model and viewport information with neural interpretation of language and visual cues (Figure~\ref{fig:method:framework}). During viewport preparation, it renders the view once and constructs a view-conditioned scene graph (VCSG) that links visible BIM elements to their model properties and spatial relations in the view. Each reference to that viewport is resolved against the same snapshot. At reference time, an LLM parses the reference into a constrained program. A symbolic module validates and executes the program over the VCSG to identify candidate elements, and a VLM scores the retained candidates in the active viewport. A final decision rule uses these scores and the grammatical number of the reference to determine whether to return the selection or abstain. Figure~\ref{fig:method:prototype-demo} illustrates this process with an implemented example.

\subsection{The view-conditioned scene graph}
\label{sec:method:vcsg}

The VCSG represents the model and viewport evidence available to the remaining modules.
As defined in Equation~\eqref{eq:method:vcsg}, it organizes the information relevant to one viewport as a typed graph.
\begin{equation}
G_{\mathrm{VCSG}} = (V, E_{\mathrm{schema}} \cup E_{\mathrm{viewport}}),
\label{eq:method:vcsg}
\end{equation}
where $V$ is the set of vertices, one for each markable IFC element instance in the active viewport.
$E_{\mathrm{schema}}$ encodes model-derived evidence, namely view-independent IFC relations, whereas $E_{\mathrm{viewport}}$ encodes viewport-derived evidence, namely spatial relations derived from the active viewport.
Each vertex represents one IFC element instance and retains its \texttt{GlobalId}, IFC class, selected properties, projected bounding box, visible ratio, and rendered pixel mask.

To construct this markable vertex set, the renderer identifies visible elements and determines which IFC element instances can enter the VCSG by combining a color image with object-index and depth buffers rendered from the same camera and geometry (Section~\ref{sec:method:implementation}).
Frustum culling first restricts the model to elements within the camera's field of view.
The object-index map then links each visible pixel to the IFC element instance that produced it, and because the renderer already knows which IFC element generated each pixel, this pixel-to-\texttt{GlobalId} correspondence is deterministic and free of segmentation inference or label-association errors.
Size checks (Table~\ref{tab:method:constants}) then admit only visible IFC element instances whose visible area covers at least 0.75\% of the frame (about 3,900 pixels at $960\times540$), so that each can receive a readable marker.
Candidate formation and relational traversal operate only on this markable vertex set $V$, so a model relation cannot reintroduce an element that is outside the active viewport or too small to mark.

\begin{table}[pos=htbp]
\centering
\caption{Candidate and decision settings of the ReferBIM framework.}
\label{tab:method:constants}
\scriptsize
\setlength{\tabcolsep}{4pt}
\renewcommand{\arraystretch}{1.10}
\renewcommand{\tabularxcolumn}[1]{p{#1}}
\begin{tabularx}{\textwidth}{@{}>{\raggedright\arraybackslash}p{2.10cm}>{\raggedright\arraybackslash}p{2.30cm}>{\raggedright\arraybackslash}p{2.15cm}>{\raggedright\arraybackslash}p{3.70cm}>{\raggedright\arraybackslash}X@{}}
\toprule
\multicolumn{2}{@{}l}{Parameter} & Value & Function & Determination \\
\midrule
Candidate eligibility & Visible contour area & $>125$ pixels at $960\times540$ & Removes rendering noise & Resolution-scaled guard that produced no additional exclusions \\
\addlinespace[2pt]
 & Visible frame share & 0.75\% of frame & Minimum area required for a readable marker & Fixed before formal evaluation \\
\midrule
Plural selection & $\theta$ & 0.50 & Per-element confirmation threshold & Fixed ex ante \\
\midrule
Singular selection & $T$ & 0.824 & Temperature for score calibration & Fitted on Calibration \\
\addlinespace[2pt]
 & $\tau$ & 0.249 & Commit threshold for ranked and singleton references & Fitted on Calibration for a 0.90 committed-accuracy criterion \\
\bottomrule
\end{tabularx}
\end{table}

\subsubsection{Model-derived evidence}
Model-derived evidence enters the VCSG as edges between elements and as attributes on each vertex. 
These edges encode how elements are decomposed, how one element hosts another, and how elements connect to each other, derived from \texttt{IfcRelAggregates}, \texttt{IfcRelVoidsElement} and \texttt{IfcRelFillsElement}, and \texttt{IfcRelConnectsPathElements}, respectively.
Doors and windows are linked directly to the wall instead of to the opening, which has no rendered surface. 
Storeys and spaces are not included in the graph for the same reason, they are not visible and therefore cannot be marked in the viewport.
Properties are taken only from what is already in the IFC file.

\subsubsection{Viewport-derived evidence}
Viewport-derived edges encode what the camera shows through directional, contact, and depth relations (Table~\ref{tab:method:predicates}), each read as ``$B$ is \emph{rel} $A$''.
Directional relations compare the centers of the projected elements, and contact means that two elements touch in the image.
Depth relations compare camera distance and are asserted only when one element visibly overlaps the other, so that elements standing side by side are not related.
Transparency is read from the material, because both a glass pane and the element behind it can be referred to.
Transparent and solid elements are therefore recorded in separate layers, so that an element behind glass keeps its own \texttt{GlobalId} and remains selectable.

To avoid irreversibly excluding plausible targets, the ReferBIM framework applies a recall-first policy during relational execution.
The graph records an edge only when its geometric evidence is clear, so it can be narrower than ordinary spatial language.
During execution, \texttt{relate} therefore also retains a candidate when a looser test, termed a \emph{recall witness} (Table~\ref{tab:method:predicates}) supports the relation.

\begin{table}[pos=htbp]
\centering
\caption{Viewport relation and superlative rules.}
\label{tab:method:predicates}
\scriptsize
\setlength{\tabcolsep}{3.5pt}
\begin{tabularx}{\textwidth}{@{}>{\raggedright\arraybackslash}p{2.75cm}>{\raggedright\arraybackslash}X>{\raggedright\arraybackslash}p{4.65cm}@{}}
\toprule
Predicate & Asserted in the graph & Recall witness used by \texttt{relate} \\
\midrule
\texttt{left\_of} & $c_x(B) < c_x(A) - \theta_{\mathrm{dir}}\min(w_A,w_B)$ & $c_x(B) < c_x(A)$ \\
\texttt{right\_of} & $c_x(B) > c_x(A) + \theta_{\mathrm{dir}}\min(w_A,w_B)$ & $c_x(B) > c_x(A)$ \\
\texttt{above} & $c_y(B) < c_y(A) - \theta_{\mathrm{dir}}\min(h_A,h_B)$ & $c_y(B) < c_y(A)$ \\
\texttt{below} & $c_y(B) > c_y(A) + \theta_{\mathrm{dir}}\min(h_A,h_B)$ & $c_y(B) > c_y(A)$ \\
\texttt{behind} & $d(B)>d(A)$, witnessed by see-through or $|m_A\cap F_B|/|F_B|\geq\theta_{\mathrm{occ}}$ & $d(B)>d(A)$ without the witness \\
\texttt{in\_front\_of} & $d(B)<d(A)$, witnessed by see-through or $|m_B\cap F_A|/|F_A|\geq\theta_{\mathrm{occ}}$ & $d(B)<d(A)$ without the witness \\
\texttt{touches} & $\exists\, p \in m_B,\, q \in m_A: \lVert p - q \rVert_\infty = 1$ (8-adjacency) & bounding-box gap proximity \\
\midrule
\multicolumn{3}{@{}l}{\textbf{Superlative selection}} \\
\midrule
Operator & Selection over $X_{\mathrm{vis}}$ & Empty-subset fallback \\
\midrule
\texttt{leftmost} & $\arg\min_{e\in X_{\mathrm{vis}}} c_x(e)$ & Apply the rule to $X$ \\
\texttt{rightmost} & $\arg\max_{e\in X_{\mathrm{vis}}} c_x(e)$ & Apply the rule to $X$ \\
\texttt{topmost} & $\arg\min_{e\in X_{\mathrm{vis}}} c_y(e)$ & Apply the rule to $X$ \\
\texttt{bottommost} & $\arg\max_{e\in X_{\mathrm{vis}}} c_y(e)$ & Apply the rule to $X$ \\
\texttt{closest} & $\arg\min_{e\in X_{\mathrm{vis}}} d(e)$ & Apply the rule to $X$ \\
\texttt{farthest} & $\arg\max_{e\in X_{\mathrm{vis}}} d(e)$ & Apply the rule to $X$ \\
\bottomrule
\end{tabularx}
\par\vspace{2pt}
\begin{minipage}{\textwidth}
\raggedright
\scriptsize
$c_x$, $c_y$, $w$, and $h$ denote the center and size of the projected bounding box ($x$ to the right, $y$ downwards), $d$ the nearest visible camera depth, $m$ the visible pixel mask, and $F$ the unoccluded projected footprint.
$X$ denotes the incoming candidate set and $X_{\mathrm{vis}}$ the candidates in $X$ with visible ratio $\geq 0.10$, with $\theta_{\mathrm{dir}}=0.50$ and $\theta_{\mathrm{occ}}=0.05$.
\end{minipage}
\end{table}

\subsection{Neural semantic parsing}
\label{sec:method:semantic-parsing}

An instruction-tuned LLM maps the referring expression $r$ to a constrained domain-specific language (DSL) program $\pi$ using fixed hand-authored examples.
For each reference, the parser receives the system prompt and examples followed by a scene-specific user message that lists the visible IFC classes, available relations, number of elements, and available properties in the viewport.
It returns only a JSON program constructed from the closed DSL.
The prompt instructs the parser to encode supported IFC and viewport constraints while omitting visual-only cues that are left to downstream visual assessment.
The 23 parser examples were developed on the Development split and contain no reference, target, or program from Calibration or Test.

\subsection{Symbolic candidate formation}
\label{sec:method:candidate-formation}

Symbolic candidate formation comprises program validation and deterministic execution over the frozen VCSG.
Execution forms $O_{\mathrm{cand}}$, which limits what the neural visual-assessment stage may assess, as defined in Equation~\eqref{eq:method:candidates}.
\begin{equation}
O_{\mathrm{cand}} = \operatorname{Execute}(\pi, G_{\mathrm{VCSG}}),
\qquad O_{\mathrm{cand}} \subseteq V.
\label{eq:method:candidates}
\end{equation}
Here, $\pi$ denotes the program produced by the parser or the looser fallback.
Similar to BIM rule checking \cite{ZhangElGohary2017,SolihinEastman2015}, a condition can be applied only when the model stored the required information and a corresponding operator exists (Table~\ref{tab:method:operators}).
If a condition is too strict, execution tends to remove the intended element before the VLM assesses it, whereas more distractors remain if it is too loose.
Therefore, the process falls back to a looser program rather than to an empty set. 
The fallback proceeds in three steps.
First, a program that cannot be parsed is replaced by \texttt{scene()}, which retains all markable elements. 
Second, the head noun of the reference (e.g.\ \emph{door}) is mapped to an IFC class via a hand-written lexicon, and a program whose target class conflicts with that class is discarded.
If the check fails or no candidates are returned, the framework retries once with a program that filters by this class alone. 
Finally, if the candidate set is still empty, candidate formation terminates as \texttt{SchemaInfeasible} and the system abstains.
\begin{table}[pos=htbp]
\centering
\caption{Closed operator set for symbolic candidate formation.}
\label{tab:method:operators}
\scriptsize
\begin{tabular}{@{}>{\raggedright\arraybackslash}p{0.35\textwidth}@{\hspace{0.8em}}>{\raggedright\arraybackslash}p{0.63\textwidth}@{}}
\toprule
Operator family & Function in symbolic candidate formation \\
\midrule
\texttt{scene()} & Initializes the candidates with the markable set \\
\texttt{filter\_class}, \texttt{filter\_property}, \texttt{filter\_property\_numeric} & Applies categorical or numeric IFC constraints from recorded values \\
\texttt{traverse} & Follows one view-independent IFC relation in the frozen graph \\
\texttt{relate} & Applies a viewport relation between candidates and in-graph anchors \\
\texttt{spatial} & Selects a screen-position or depth superlative \\
\texttt{partially\_visible} & Applies a visible-ratio condition \\
\bottomrule
\end{tabular}
\end{table}

Once a program has been accepted, the executor applies its operators in sequence to the markable set, where class operators also retain supported IFC subtypes and traversal operators follow the schema relations of Section~\ref{sec:method:vcsg}.
Two execution patterns illustrate how the ReferBIM framework handles relational and superlative references.
For ``the door behind the column'', \texttt{filter\_class(scene(), IfcDoor)} forms the target candidates, \texttt{filter\_class(scene(), IfcColumn)} forms the anchors, and \texttt{relate} evaluates the requested \texttt{behind} relation.
If the anchor branch returns no elements, the executor has no evidence that the relation is false.
It therefore treats the relation as unknown and passes the target candidates through unchanged.
When anchors are available, a candidate is retained if either a stored VCSG edge or the corresponding recall witness supports the relation.

The behavior of superlatives such as ``closest'' and ``rightmost'' depends on the grammatical number of the reference.
A deterministic rule that reads only the reference wording decides whether the reference is plural.
The reference is plural if its head noun phrase contains an explicit set quantifier, such as \emph{all}, \emph{both}, or a numeral, or uses plural noun morphology, and singular otherwise.
For a singular reference, \texttt{spatial} selects one extremum among the sufficiently visible candidates.
For a plural reference, it leaves the incoming set unchanged so that the plural-selection rule can evaluate every retained candidate.
For example, ``the closest external wall'' filters visible external walls by class and property before \texttt{spatial} selects the candidate with the smallest camera depth (Listing~\ref{lst:method:dsl-example}).

\lstdefinestyle{dsl}{
  basicstyle=\ttfamily\scriptsize,
  backgroundcolor=\color{black!4},
  frame=single,
  framerule=0.3pt,
  rulecolor=\color{black!25},
  numbers=left,
  numberstyle=\tiny\color{black!55},
  numbersep=8pt,
  keywords={},
  keywordstyle={},
  mathescape=false,
  breaklines=true,
  columns=fullflexible,
  keepspaces=true,
  showstringspaces=false,
  captionpos=t,
  xleftmargin=2.4em,
  framexleftmargin=2.4em,
  xrightmargin=6pt,
  framexrightmargin=6pt,
  framextopmargin=5pt,
  framexbottommargin=5pt,
  aboveskip=0.8em,
  belowskip=0.8em
}

\renewcommand{\lstlistingname}{Listing}
\begin{lstlisting}[style=dsl,float=htbp,caption={DSL program for ``the closest external wall''.},label={lst:method:dsl-example}]
spatial(
  filter_property(
    filter_class(scene(), IfcWall),
    Pset_WallCommon.IsExternal, true),
  closest)
\end{lstlisting}

\subsection{Neural visual assessment}
\label{sec:method:visual-assessment}

Neural visual assessment converts the symbolically formed candidate set $O_{\mathrm{cand}}$ into candidate-level scores by first creating a reference-specific Set-of-Mark viewport in which each candidate is overlaid with a decimal marker and semi-transparent fill on the original red-green-blue (RGB) viewport.
The resulting representation adapts Set-of-Mark prompting \cite{Yang2023} to controlled BIM rendering and allows the VLM to distinguish the surviving candidates.
The overlay reuses the frozen per-element identity masks, so each marker keeps its \texttt{GlobalId} association.

The VLM then assesses each marked candidate independently, including when $O_{\mathrm{cand}}$ contains only one candidate, because a syntactically valid program may still encode the wrong interpretation.
For each candidate $o_k$, an IFC element instance identified by marker $k$, the VLM receives the Set-of-Mark viewport $I_{\mathrm{SoM}}$ and reference $r$ and answers the same two-way question.
The raw relevance score $z_k$ in Equation~\eqref{eq:method:vlm-score} is computed by summing the first-token probability mass of the permitted \texttt{yes} variants and normalizing it over the combined mass of the permitted \texttt{yes} and \texttt{no} variants.
\begin{equation}
z_k = P(\text{yes}\mid I_{\mathrm{SoM}}, r, o_k), \qquad z_k \in [0,1].
\label{eq:method:vlm-score}
\end{equation}
The ReferBIM framework uses this independent candidate assessment as its pointwise binary readout \cite{Liu2009LearningToRank}, and Section~\ref{sec:val:configuration-readout} compares the pointwise design with a listwise alternative.

\subsection{Selection and abstention}
\label{sec:method:selection-abstention}

Selection and abstention operate only when symbolic candidate formation has produced a non-empty candidate set.
The selection and abstention layer chooses the applicable decision rule from the grammatical number of the reference and the resulting candidate count.
Ranked singular selection applies to a singular reference with several candidates, singleton confirmation applies to a singular reference with one candidate, and plural selection by per-element confirmation applies to a plural reference.
The layer returns a singular selection, a plural selection set, or an abstention.

For a singular reference with several candidates, the pointwise candidate scores are calibrated before the leading candidate is evaluated against the commit threshold.
Calibration converts the raw scores $z_k$ into candidate probabilities $p_k$ using the fitted temperature $T$, as defined in Equation~\eqref{eq:method:power-scaling}.
\begin{equation}
p_k = \frac{\max(z_k,\varepsilon)^{1/T}}
{\sum_j \max(z_j,\varepsilon)^{1/T}}, \qquad T > 0,
\label{eq:method:power-scaling}
\end{equation}
Because $z_k$ is a probability, the ReferBIM framework uses power-scaling and normalizes the raw probabilities across candidates to adapt post-hoc temperature scaling \cite{Guo2017Calibration}.
Here, $\varepsilon=10^{-12}$ prevents division by zero, and the transformation keeps the candidate ranking unchanged and makes the probabilities sum to one, so each $p_k$ is a candidate's share.
The top candidate is committed only if its share $p_1$ reaches the threshold $\tau$; otherwise, the framework abstains.
Since the shares sum to one, the top share tends to shrink as more candidates compete, which makes abstention more likely.
Both $T$ and $\tau$ are fitted on Calibration (Table~\ref{tab:method:constants}, Section~\ref{sec:val:calibrated-evaluation}).

With a single candidate, its share is always one, so singleton confirmation instead compares its raw score $z_1$ with $\tau$.
The VLM can thus still reject a single candidate left by a wrong program or by a reference with no target.

A plural reference may have several targets, so per-element confirmation selects every candidate whose own score $z_e$ reaches $\theta=0.50$ and abstains if none does.

The decision record notes where an abstention occurs.
\texttt{SchemaInfeasible} means that candidate formation finds no candidate; rather than being absent, the target might be outside the view, hidden, or too small to mark.
\texttt{LowConfidence} means that the candidates fail the decision rule.

\subsection{Implementation}
\label{sec:method:implementation}

The ReferBIM framework is implemented as a Python pipeline with separate viewport-preparation and reference-selection stages.
Viewport preparation combines Blender Workbench rendering \cite{BlenderWorkbench2026} with PyTorch3D rasterization \cite{Ravi2020PyTorch3D} to produce camera-aligned color images, element-identity masks, and depth maps.
IfcOpenShell provides direct access to IFC entities and their properties defined by the IFC data schema \cite{ISO2024IFC,IfcOpenShellDocs2026}, and the NetworkX library \cite{Hagberg2008NetworkX} is used to store the VCSG.
At reference time, the ReferBIM framework records each selection outcome together with the decisions made at each stage. The Blender add-on highlights the selected elements or indicates abstention and displays the intermediate results and decision record without modifying the model (Figure~\ref{fig:method:prototype-demo}).

The semantic parser uses DeepSeek-V4-Flash-0731 \cite{DeepSeekAI2026V4,DeepSeekAI2026Flash0731}. A four-bit Qwen3-VL 4B model and a bfloat16 Qwen3-VL 32B model \cite{Bai2025Qwen3VL} are used as local VLMs, both loaded through Transformers \cite{Wolf2020Transformers}, while the largest comparison uses Qwen3-VL-235B-A22B-Instruct \cite{Bai2025Qwen3VL} served in FP8 by a hosted service. The parser and the hosted visual model are accessed through OpenRouter, with the permitted provider endpoint declared in each configuration \cite{OpenRouter2026Routing}.
Supplementary Section S1 reports all prompts, the parser examples, and the CLIP scoring rule.

\section{ifc-bench-VG}
\label{ch:setup}

Existing BIM question-answering and visual grounding benchmarks do not evaluate language-conditioned \texttt{GlobalId} selection in an active viewport together with flexible target cardinality and abstention (Section~\ref{sec:related:3dvg}).
\textbf{ifc-bench-VG} is proposed to address this gap as a visual grounding benchmark for BIM and is publicly available at \url{https://huggingface.co/datasets/ifc-bench/ifc-bench-VG}.
Its 1,000 instances from 15 IFC models are partitioned by source model and support both end-to-end exact-set evaluation and stage-level diagnosis of candidate retention and downstream selection errors.
This section defines the benchmark instance and its taxonomy (Section~\ref{sec:setup:taxonomy}), describes its construction (Section~\ref{sec:setup:pipeline}), and reports its composition and source-model partitioning (Section~\ref{sec:setup:composition}).

\subsection{Benchmark instance and taxonomy}
\label{sec:setup:taxonomy}
\label{sec:taxonomy:status}

An IFC model, an active rendered viewport with a frozen camera state, a referring expression, and its ground truth.
The ground truth comprises a target status and the set of target \texttt{GlobalId}s in that snapshot, which is empty when the reference has no target.
Each target is one rendered IFC element instance with its own \texttt{GlobalId}.
A multi-target set therefore counts whole elements rather than their parts or surfaces, so rendered parts of aggregates such as curtain walls and stairs are merged under the parent \texttt{GlobalId}.
Non-rendered \texttt{IfcOpeningElement} instances and IFC type objects are never targets.

On this basis, each reference stores one of four target statuses, \texttt{single-target}, \texttt{multi-target}, \texttt{absent}, and \texttt{view-infeasible}, which map to three target regimes.
A \textbf{single-target} reference denotes one eligible IFC element instance, whereas a \textbf{multi-target} reference denotes two or more same-class IFC element instances and is graded against their complete \texttt{GlobalId} set.
Mixed-class sets remain outside the present task.
The \texttt{absent} and \texttt{view-infeasible} statuses form the \textbf{zero-target} regime because neither provides a selectable IFC element instance in the active viewport.
An \texttt{absent} reference has no eligible instance of the annotated IFC class in the model, even if visually similar geometry assigned to another class is present.
By contrast, a \texttt{view-infeasible} reference denotes an intended element that is unavailable in the markable set, and its \texttt{GlobalId} is retained only for diagnosis.
Both zero-target subtypes are therefore scored against an empty target set.
Target regime thus describes the benchmark ground truth, whereas commitment and abstention describe the framework outcome.

\begin{figure}[pos=htbp]
\centering
\includegraphics[width=\textwidth]{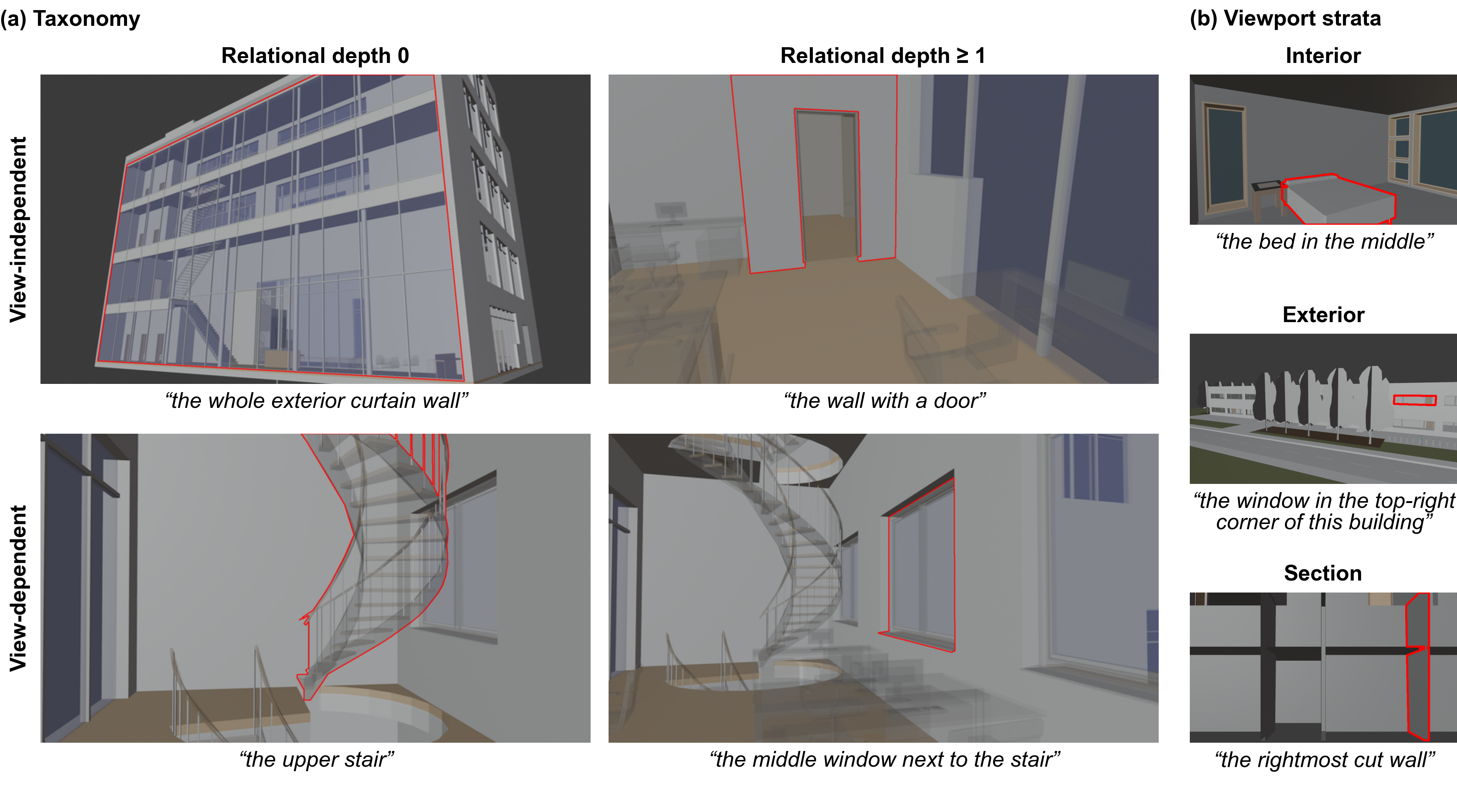}
\caption{Benchmark examples: (a) the two-axis taxonomy, with one reference per cell, and (b) the interior, exterior, and section viewport strata. Red outlines mark the target elements.}
\label{fig:data:examples}
\end{figure}

Every reference is annotated with an executable program written with the operators of the semantic parser (Table~\ref{tab:method:operators}).
Relational depth counts the anchors that the minimal annotated program needs.
For example, ``the leftmost door'' has depth 0, whereas ``the door behind the column'' has depth 1 because the door is located through the column.
View dependence records whether the answer can change when the camera moves.
For example, ``the external wall'' is view-independent because IFC data alone resolve it, whereas ``the leftmost door'' is view-dependent because it relies on a visible cue, such as screen position, occlusion, or visibility.
The two labels form the four taxonomy cells in Figure~\ref{fig:data:examples}a.

\subsection{Benchmark construction}
\label{sec:setup:pipeline}

Benchmark construction comprises five steps: a formative language survey that informs reference wording (Section~\ref{sec:setup:survey}), followed by source-model normalization, viewport sampling, target eligibility, and reference authoring with target verification (Section~\ref{sec:setup:corpus}).

\subsubsection{Formative language survey}
\label{sec:setup:survey}

To ground reference authoring in observed AEC and BIM language use, a formative survey of 15 AEC or BIM participants elicited 450 expressions for 30 marked targets from two preliminary Development models.
Most responses (91.8\%) named the target class, although one third used a colloquial synonym rather than the IFC class term.
Participants also used class-only, attributive, egocentric, relational, and ordinal referring strategies.
These lexical and referential patterns informed benchmark construction by permitting colloquial class names and incorporating the observed strategy types without imposing a fixed reference template.
Supplementary Section S2 reports the survey design and results, together with the length and relation vocabulary of the benchmark references.

\subsubsection{Benchmark instance construction}
\label{sec:setup:corpus}
\label{sec:taxonomy:mechanisms}
\label{sec:setup:authoring}

ifc-bench-VG uses 15 architectural IFC models selected from the collection released with ifc-bench \cite{Hellin2026ifcbench} and normalizes them to stabilize geometry import while preserving geometry, coordinates, \texttt{GlobalId}s, properties, and product counts.
Only the source models were inherited from this collection, while all viewports, references, annotations, and partitions were constructed for this study.
From these normalized models, viewport sampling covers interior, exterior, and section strata according to the geometry and spatial context available in each model (Figure~\ref{fig:data:examples}b), where interior views combine room-centered and walkthrough cameras, exterior views place cameras around the building envelope, and section views apply a vertical cut to expose otherwise hidden assemblies.
Cameras were placed by a per-stratum sampler, and the final viewports were selected manually to maximize viewpoint diversity.
All sampled viewports retain perspective projection, which means that the section stratum consists of clipped perspective views and the benchmark excludes orthographic plans, sections, and elevations.

A visible IFC element instance was eligible as a benchmark target only if it belonged to the frozen markable set defined in Section~\ref{sec:method:vcsg} and no more than 70\% of its projected footprint was occluded.
This occlusion ceiling applies only to benchmark construction and does not change the ReferBIM framework's candidate set.
A viewport normally contributes one or two references, and an IFC element instance appears as a target no more than five times, limiting repeated evidence from any single view or element.
After positive-target eligibility was fixed, zero-target references were constructed deliberately rather than recovered from failed positives, following the two target-status definitions in Section~\ref{sec:taxonomy:status}.
Multi-target references may also retain a visible same-class distractor, so they require complete-set interpretation.
Together, these controls define the positive target population, limit repeated evidence, and keep zero-target cases intentional.

Guided by the formative survey, the first author wrote all 1,000 references, comprising 835 visible-target references written while viewing each highlighted target and 165 zero-target references constructed from scene inventories.
A second co-author flagged phrasings that did not read naturally and turned them into a fixed style guide, under which a large language model (Claude Haiku) revised the wording of 314 references for grammar and idiom while preserving each reference's target set, grammatical number, ordinals, spatial frame, and relational anchors.
Finally, the first author verified every target set and target status against the corresponding frozen viewport and IFC model.
Together, these five steps make every reference and its \texttt{GlobalId} target set traceable to a fixed model-view state.

\begin{figure}[pos=htbp]
\centering
\includegraphics[width=\textwidth]{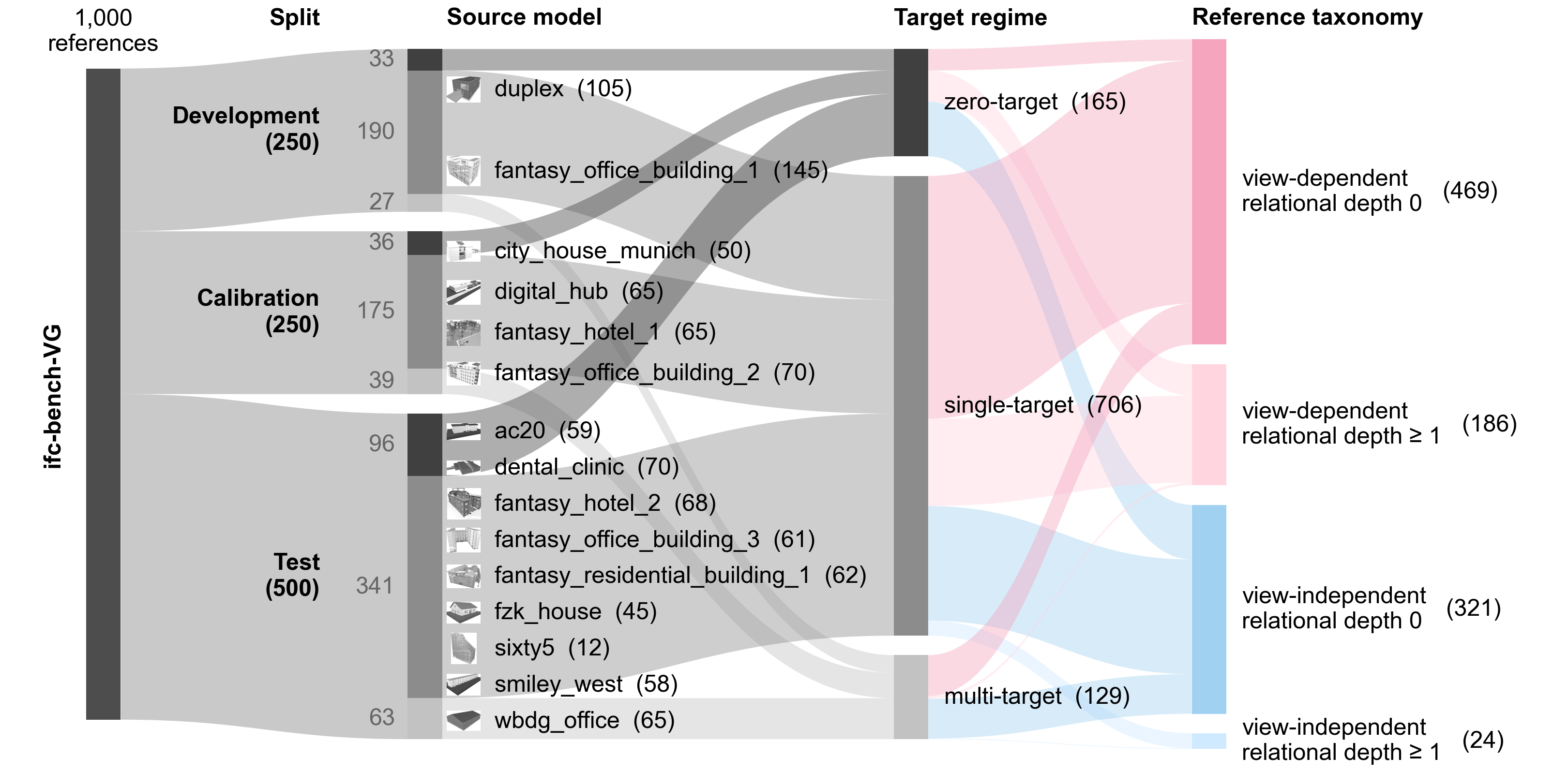}
\caption{Benchmark composition. Each split bar is divided into its zero-, single-, and multi-target references.}
\label{fig:data:composition}
\end{figure}

\subsection{Benchmark composition and source-model partitioning}
\label{sec:setup:composition}
\label{sec:taxonomy:distribution}
\label{sec:setup:splits}

ifc-bench-VG partitions the 15 source models into Development, Calibration, and Test, with no model shared across splits (Figure~\ref{fig:data:composition}).
Development supports benchmark and framework construction, Calibration fits the decision operating point, and Test evaluates generalization to source models not used in either preceding stage.
This separation reduces model-specific overfitting and prevents elements or viewports from recurring across splits.

Single-target references form the majority in every split.
Figure~\ref{fig:data:composition} traces this distribution from split through source model and target regime to the two taxonomy axes, with band width representing the number of references.
Reported denominators preserve this achieved composition rather than imposing equal target-regime shares.
Because each source model belongs to one split, target classes are not balanced across splits, although Calibration and Test have similar class shares.
Relational depth $\geq1$ applies to 210 of 1,000 references.

The retained models cover office, residential, hospitality, and healthcare buildings, but all are architectural and six originate from the same university coursework cohort.
The supported unit of generalization is therefore an unseen source model within this collection, for English references to architectural IFC elements in perspective viewports, and not other disciplines, non-rendered entities, or the wider population of commercial BIM models.

\section{Experimental design}
\label{ch:validation}

\begin{figure}
\centering
\includegraphics[width=\textwidth,height=0.92\textheight,keepaspectratio]{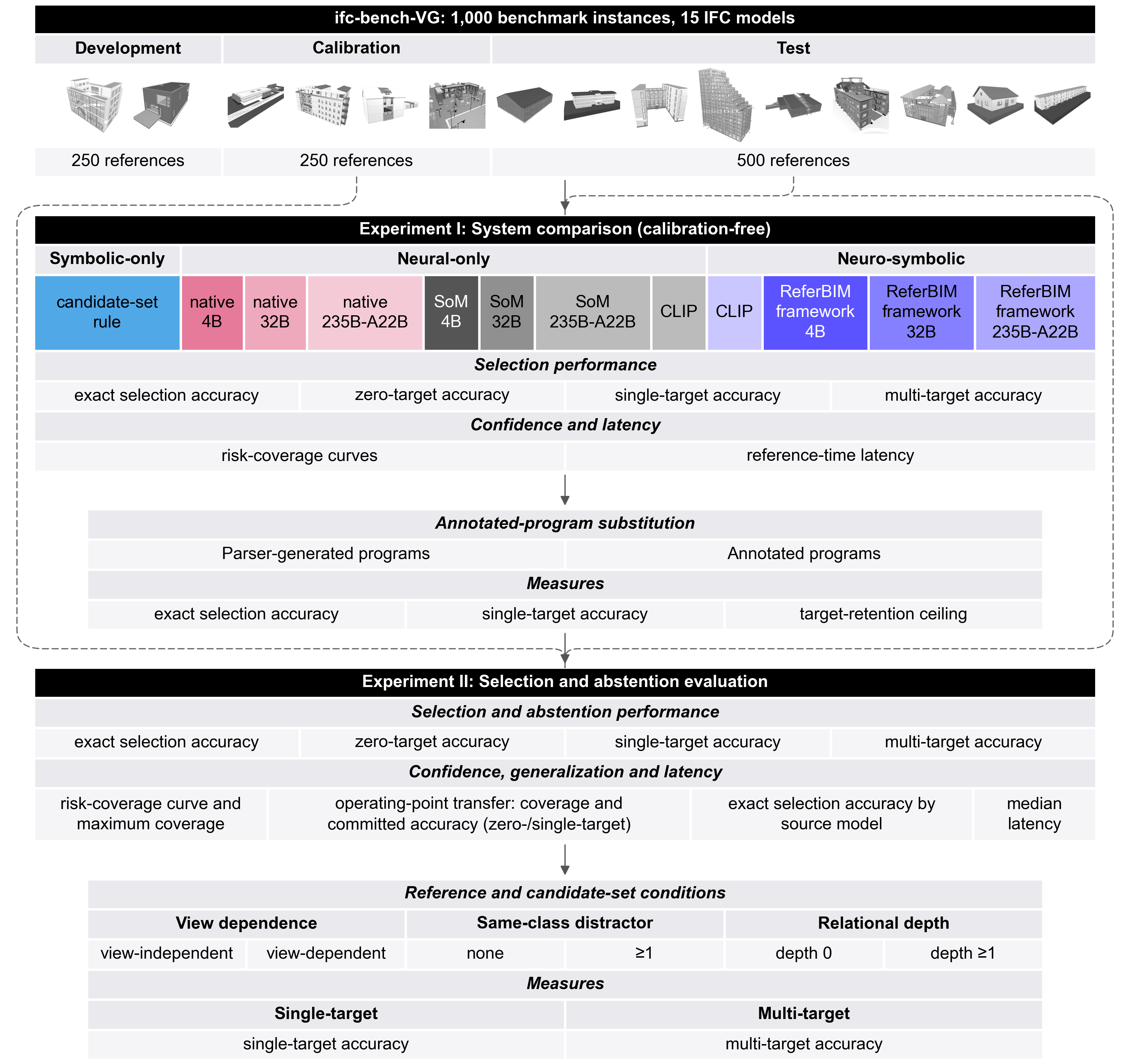}
\caption{Experimental design. The source-model-disjoint splits of ifc-bench-VG feed two experiments on the 500 Test references: Experiment I compares twelve calibration-free conditions and includes the annotated-program substitution, and Experiment II evaluates the ReferBIM framework 4B configuration at the operating point fitted on Calibration. Dashed lines show which split feeds each experiment. Development is used beforehand only to fix the evaluated configuration (Section~\ref{sec:val:development}). Each block lists its comparisons and principal measures.}
\label{fig:val:design}
\end{figure}

The evaluation comprises two experiments on the source-model-disjoint partition of ifc-bench-VG described in Section~\ref{ch:setup} (Figure~\ref{fig:val:design}).
Development is used only to fix the evaluated configuration, Calibration fits the decision parameters, and Test provides the 500 references from nine unseen source models evaluated in both experiments.
Experiment~I (Section~\ref{sec:val:system-comparison}) compares the ReferBIM framework with symbolic-only and neural-only baselines in terms of exact selection accuracy and reference-time latency without calibration.
Experiment~II (Section~\ref{sec:val:calibrated-evaluation}) evaluates exact selection and abstention across zero-, single-, and multi-target references using decision parameters fitted on Calibration.

\subsection{Development configuration}
\label{sec:val:development}

Two choices of the evaluated configuration were made on the 250 Development references with the ReferBIM framework 4B configuration, without calibration.

\label{sec:val:configuration-readout}
The first choice is between pointwise assessment, which asks one \texttt{yes}-or-\texttt{no} question per candidate (Section~\ref{sec:method:visual-assessment}), and listwise assessment, which asks the VLM to name one marker in a single call \cite{Liu2009LearningToRank,Liu2025LamRA}.
Pointwise assessment was adopted because it reached higher single-target accuracy on the 190 single-target references (0.774 versus 0.737, with 12 references corrected and 5 degraded), gives every candidate its own score, and works with hosted models that do not return the full marker distribution.
Its cost is about twice as many VLM calls per reference (2.26 versus 1.09).

\label{sec:val:configuration-resolution}
The second choice is the render resolution, because higher-resolution images produce more visual tokens and slow the VLM \cite{Bai2025Qwen3VL,Vasu2025FastVLM}.
Rendering at $960\times540$ instead of $1920\times1080$ was adopted because it reduced median latency from 0.318\,s to 0.103\,s while leaving exact selection accuracy essentially unchanged (0.724 versus 0.712, with 8 references corrected and 5 degraded).
These runs and the local conditions of both experiments use one NVIDIA RTX PRO 6000 Blackwell Max-Q Workstation Edition GPU with 96\,GB memory and a 300\,W power limit.

\subsection{Experiment I: System comparison}
\label{sec:val:system-comparison}

Experiment~I compares exact selection accuracy and reference latency across twelve conditions on the 500 Test references without calibration.
Without the temperature $T$ and commit threshold $\tau$, the ReferBIM framework commits the top-scored candidate for every singular reference with a non-empty candidate set, and the singleton assessment is recorded without gating this commitment.
A singular reference therefore abstains only when no candidate survives candidate formation.
Plural references keep the fixed per-element threshold $\theta=0.50$, and prompt-level non-answers of the neural-only conditions count as abstentions.
The following subsections define the conditions (Section~\ref{sec:val:conditions}), the measures (Section~\ref{sec:val:system-comparison-performance}), and the annotated-program diagnostic (Section~\ref{sec:val:gold}).

\subsubsection{Conditions}
\label{sec:val:conditions}

Table~\ref{tab:val:arms} lists the conditions, which span symbolic-only, neural-only, and neuro-symbolic grounding and can all return zero, one, or multiple IFC elements.
\emph{Neural-only native} grounding gives Qwen3-VL only the unmarked viewport and maps its returned image points to markable \texttt{GlobalId}s through the renderer's object-index maps.
The neural-only conditions assess all markable elements, whereas their neuro-symbolic counterparts assess only the symbolically formed candidates, and \emph{Neural-only SoM} and \emph{ReferBIM framework} share the same renderer-derived identity masks and marker-to-\texttt{GlobalId} mapping.
At each Qwen3-VL scale (4B, 32B, and 235B-A22B), native point grounding provides the baseline for comparing complete system configurations. We report $\Delta$ versus native as the difference in exact selection accuracy, in percentage points, between each condition and native grounding at the same scale.
The paired CLIP condition was tested to isolate the contribution of symbolic candidate filtering by holding the visual model, crop representation, and selection rule fixed.
These pairs test the design expectation that symbolic candidate formation narrows visual search and reduces latency, while the symbolic-only condition tests whether visual assessment contributes when the candidate set contains several elements.
The 4B, 32B, CLIP, and symbolic-only conditions run on the GPU specified in Section~\ref{sec:val:configuration-resolution}, whereas the 235B-A22B conditions use the hosted FP8 endpoint of Section~\ref{sec:method:implementation} with fallback routing disabled because no available machine could hold the bfloat16 weights.
Because model scale, weight precision, and serving environment vary together, each scale represents a complete system configuration.

\begin{table}[pos=htbp]
\centering
\caption{Experiment I conditions.}
\label{tab:val:arms}
\scriptsize
\setlength{\tabcolsep}{2.5pt}
\begin{tabularx}{\textwidth}{@{}>{\raggedright\arraybackslash}p{1.95cm}>{\raggedright\arraybackslash}p{2.70cm}>{\centering\arraybackslash}p{1.10cm}>{\raggedright\arraybackslash}p{3.80cm}>{\raggedright\arraybackslash}p{2.95cm}>{\raggedright\arraybackslash}X@{}}
\toprule
Model & Configuration & Symbolic & Visual assessment & Singular selection & Plural selection \\
\midrule
- & Symbolic-only & \checkmark & None & Commit if $|O_{\mathrm{cand}}|=1$ & Commit non-empty $O_{\mathrm{cand}}$ \\
\cmidrule{1-6}
Qwen3-VL & Neural-only native & $\times$ & Native point grounding & First resolved point & Distinct resolved point set \\
4B, 32B, & Neural-only SoM & $\times$ & Nominate, then confirm & Nominee & Confirmed nominated set \\
235B-A22B$^{\dagger}$ & ReferBIM framework & \checkmark & Pointwise binary assessment & Top-scored element & Per-element confirmation \\
\cmidrule{1-6}
CLIP ViT-B/32 & Neural-only CLIP & $\times$ & Independent crop-text scoring & Highest-scoring element & Elements meeting $\theta$ \\
 & Neuro-symbolic CLIP & \checkmark & Independent crop-text scoring & Highest-scoring element & Elements meeting $\theta$ \\
\bottomrule
\end{tabularx}
\par\vspace{2pt}
\begin{minipage}{\textwidth}
\raggedright
\scriptsize
\checkmark{} indicates symbolic candidate formation.
$^{\dagger}$Qwen3-VL-235B-A22B, served in FP8 by a hosted provider.
\end{minipage}
\end{table}

\subsubsection{Measures}
\label{sec:val:system-comparison-performance}
\label{sec:val:system-comparison-confidence-latency}

Selection performance is graded on complete sets of IFC \texttt{GlobalId}s.
With ground-truth target set $Y_i$ and committed set $\hat{Y}_i$, which is a singleton for a singular commitment, the selection set $S_i$ for a plural commitment, and $\varnothing$ for an abstention, exact selection accuracy over $N$ references is defined in Equation~\eqref{eq:validation:exact-accuracy} as
\begin{equation}
\operatorname{ExactSelectionAccuracy}
=
\frac{1}{N}
\sum_{i=1}^{N}
\mathbb{I}\!\left(\hat{Y}_i=Y_i\right).
\label{eq:validation:exact-accuracy}
\end{equation}
A committed set is therefore exact only if it contains every target and no other element.
The same criterion is reported within each target regime as zero-, single-, and multi-target accuracy, where a zero-target reference is correct only when the framework abstains.

Risk-coverage curves evaluate how well each condition's confidence orders its answers over all 500 Test references \cite{ElYanivWiener2010,GeifmanElYaniv2017}.
Confidence denotes the condition-specific score available for this ordering and is not necessarily a calibrated probability.
At a threshold $t$, a condition commits every candidate whose confidence is at least $t$, and the commitment is correct only when this set matches the target set.
The curves apply this rule to all references, including singular ones, whereas the deployed framework commits only the top-ranked candidate for a singular reference.
For an evaluated reference set $R$, coverage and committed accuracy are defined in Equation~\eqref{eq:validation:selective-measures} as
\begin{equation}
\operatorname{Coverage}(t)=\frac{\text{commitments at }t}{|R|},
\qquad
\operatorname{CommittedAccuracy}(t)=\frac{\text{exact commitments at }t}{\text{commitments at }t},
\label{eq:validation:selective-measures}
\end{equation}
and selective risk is $1-\operatorname{CommittedAccuracy}(t)$.
Higher coverage means fewer abstentions and higher committed accuracy means more reliable commitments, but the two are read together because more abstention can raise committed accuracy simply by reducing the number of commitments.
A lower risk-coverage curve means that incorrect answers receive lower confidence and can be removed earlier through abstention.
Maximum coverage is the share of $R$ that reaches the confidence decision, so references that abstain before it lower this structural ceiling.
A condition without a confidence score contributes only its attained operating point.

Reference-time latency is the wall-clock time from the start of condition-specific inference until the condition returns a selection outcome.
It excludes viewport preparation, one-off model or connection startup, a new semantic-parser request, and subsequent BIM-tool execution or selection feedback, so it covers the grounding pathway of one selection turn.
Each reference contributes one latency observation, and mean latency is compared only among the locally served conditions because the hosted 235B-A22B observations also contain provider and network time.
For context, human-computer interaction research associates approximately 100 milliseconds with perceptual fusion, 1 second with a cognitive operation, and 10 seconds with a unit task \cite{LiuHeer2014Latency}.

\subsubsection{Annotated-program diagnostic}
\label{sec:val:gold}

An annotated-program substitution replaces the parser output of the ReferBIM framework 4B configuration with the reference's annotated program while keeping execution, visual assessment, and selection unchanged, so the contrast measures what semantic parsing, program validation, and retry together lose.
It reports exact selection accuracy, single-target accuracy, and the target-retention ceiling, the proportion of single-target references whose target survives candidate formation.

\subsection{Experiment II: Selection and abstention evaluation}
\label{sec:val:calibrated-evaluation}

Experiment~II evaluates how reliably the ReferBIM framework selects the exact target elements or abstains at the calibrated operating point. For zero-target references, we measure how often the system abstains. For single- and multi-target references, we distinguish exact selections, incorrect selections, and abstentions.
The following subsections describe the calibration step (Section~\ref{sec:val:calibrated-performance}) and the reported analyses (Section~\ref{sec:val:calibrated-confidence-latency}).

\subsubsection{Calibration}
\label{sec:val:calibrated-performance}

Calibration first fits the temperature $T$ by minimizing mean negative log-likelihood over the 89 of the 90 Calibration references reaching ranked singular selection whose target survives candidate formation \cite{Guo2017Calibration}.
It then selects the commit threshold over the 169 zero- and single-target Calibration references that reach the confidence decision according to Equation~\eqref{eq:validation:tau-fit},
\begin{equation}
\tau^{*}
=
\min\left\{
t\in\mathcal{T}\mid
\operatorname{CommittedAccuracy}_{\mathrm{Calibration}}(t)\geq 0.90
\right\},
\label{eq:validation:tau-fit}
\end{equation}
where $\mathcal{T}$ is the set of observed thresholds, while $\theta=0.50$ remains fixed ex ante for plural references.
Both fitted values are applied to Test without adjustment.
Each Test outcome is then graded as a commitment or an abstention.
On a zero-target reference, a commitment is a false acceptance and an abstention is a true rejection.
When a target exists, an exact commitment is a true acceptance, an incorrect commitment is a false acceptance, and an abstention is a false rejection.

\subsubsection{Reported analyses}
\label{sec:val:calibrated-confidence-latency}
\label{sec:val:reference-candidate-characteristics}

The analysis reports exact selection accuracy by target regime and computes coverage and committed accuracy over the 437 zero- and single-target references, the only regimes governed by $\tau$, and compares them with the Calibration values.
A multi-target error profile counts the single-element insertions and deletions separating each non-exact set from its target set, with abstentions counted separately.
Median latency is reported by visual-assessment path (none, single-candidate, or multi-candidate).
Exact selection accuracy is also reported for each of the nine Test source models, which characterizes generalization within the benchmark rather than transfer across software, organizations, or the wider population of BIM projects, and these values remain descriptive because model sizes and target-regime compositions differ.
Finally, single- and multi-target references are grouped by view dependence and by whether at least one same-class distractor remains in the candidate set, with relational depth reported descriptively.

\section{Results}
\label{ch:results}

This section reports the two experiments of Section~\ref{ch:validation} in order, first the system comparison (Section~\ref{sec:res:system-comparison}) and then the calibrated evaluation (Section~\ref{sec:res:calibrated-evaluation}).

\subsection{Experiment I: System comparison}
\label{sec:res:system-comparison}

Experiment~I reports selection performance across scales, then confidence and latency, and finally the annotated-program substitution, which localizes losses before visual assessment.

\subsubsection{Selection performance}
\label{sec:res:system-comparison-performance}

Across the 12 calibration-free conditions evaluated on the 500 Test references, the ReferBIM framework achieves the highest exact selection accuracy among the Qwen3-VL configurations at all three evaluated scales (Table~\ref{tab:res:arms}).
Relative to native grounding at the same scale, the ReferBIM framework improves exact selection accuracy by 17.0, 23.8, and 19.8 percentage points at 4B, 32B, and 235B-A22B, respectively.
It also outperforms both matched neural-only counterparts within every target regime at each scale.
Across the ReferBIM framework conditions, exact selection accuracy ranges from 0.860 for the 4B condition to 0.894 for the hosted FP8 235B-A22B condition, a difference of only 3.4 percentage points.

\begin{table}[pos=htbp]
\centering
\caption{Calibration-free system comparison.}
\label{tab:res:arms}
\scriptsize
\setlength{\tabcolsep}{3pt}
\begin{tabularx}{\textwidth}{@{}>{\raggedright\arraybackslash}p{2.65cm}>{\raggedright\arraybackslash}p{2.70cm}>{\centering\arraybackslash}p{1.15cm}*{5}{>{\centering\arraybackslash}X}@{}}
\toprule
Model & Configuration & Symbolic & \multicolumn{2}{c}{All Test references} & \multicolumn{3}{c}{By target regime} \\
\cmidrule(lr){4-5}\cmidrule(l){6-8}
 & & & Exact selection accuracy (0-1) & $\Delta$ vs native & Zero-target accuracy (0-1) & Single-target accuracy (0-1) & Multi-target accuracy (0-1) \\
\midrule
- & Symbolic-only & \checkmark & 0.576 & - & 0.979 & 0.449 & 0.651 \\
\cmidrule{1-8}
Qwen3-VL 4B & Neural-only native & $\times$ & 0.690 & 0.0 & 0.771 & 0.751 & 0.238 \\
 & Neural-only SoM & $\times$ & 0.638 & -5.2 & 0.448 & 0.751 & 0.317 \\
 & ReferBIM framework & \checkmark & \textbf{0.860} & +17.0 & 0.969 & 0.877 & 0.603 \\
\cmidrule{1-8}
Qwen3-VL 32B & Neural-only native & $\times$ & 0.638 & 0.0 & 0.438 & 0.762 & 0.270 \\
 & Neural-only SoM & $\times$ & 0.724 & +8.6 & 0.458 & 0.824 & 0.587 \\
 & ReferBIM framework & \checkmark & \textbf{0.876} & +23.8 & 0.969 & 0.891 & 0.651 \\
\cmidrule{1-8}
Qwen3-VL 235B-A22B$^{\dagger}$ & Neural-only native & $\times$ & 0.696 & 0.0 & 0.667 & 0.789 & 0.238 \\
 & Neural-only SoM & $\times$ & 0.710 & +1.4 & 0.302 & 0.853 & 0.556 \\
 & ReferBIM framework & \checkmark & \textbf{0.894} & +19.8 & 0.969 & 0.903 & 0.730 \\
\cmidrule{1-8}
CLIP ViT-B/32 & Neural-only CLIP & $\times$ & 0.190 & - & 0.052 & 0.264 & 0.000 \\
 & Neuro-symbolic CLIP & \checkmark & 0.686 & - & 0.969 & 0.674 & 0.317 \\
\bottomrule
\end{tabularx}
\par\vspace{2pt}
\begin{minipage}{\textwidth}
\raggedright
\scriptsize
\checkmark{} indicates symbolic candidate formation; bold marks the ReferBIM framework rows; Table~\ref{tab:val:arms} defines each configuration.
$\Delta$ vs native: difference from native grounding with the same model, in percentage points.
$^{\dagger}$Qwen3-VL-235B-A22B, served in FP8 by a hosted provider.
\end{minipage}
\end{table}

The matched comparisons provide complementary evidence about symbolic candidate formation.
The ReferBIM framework exceeds its matched Set-of-Mark neural-only counterparts by 15.2 to 22.2 percentage points in exact selection accuracy across the three Qwen3-VL scales.
The controlled CLIP pair increases exact selection accuracy from 0.190 to 0.686 when symbolic candidate formation limits the assessed candidate set.
Symbolic-only and the ReferBIM framework 4B configuration reach similar zero- and multi-target accuracy, but visual assessment nearly doubles single-target accuracy (Table~\ref{tab:res:arms}).
Across the neural-only Qwen3-VL configurations, Set-of-Mark assessment achieves higher multi-target accuracy than native grounding at every scale and equal or higher single-target accuracy, but their zero-target ordering varies with scale.
Overall, the matched comparisons support symbolic candidate formation as a major source of the ReferBIM framework's advantage, while the symbolic-only condition indicates that neural visual assessment contributes most clearly to single-target selection after candidate filtering.
Multi-target accuracy nevertheless remains below single-target accuracy at every scale, leaving complete multi-target recovery as the principal performance limitation.

\subsubsection{Confidence and latency}
\label{sec:res:system-comparison-confidence-latency}

\begin{figure}[pos=htbp]
\centering
\includegraphics[width=\textwidth]{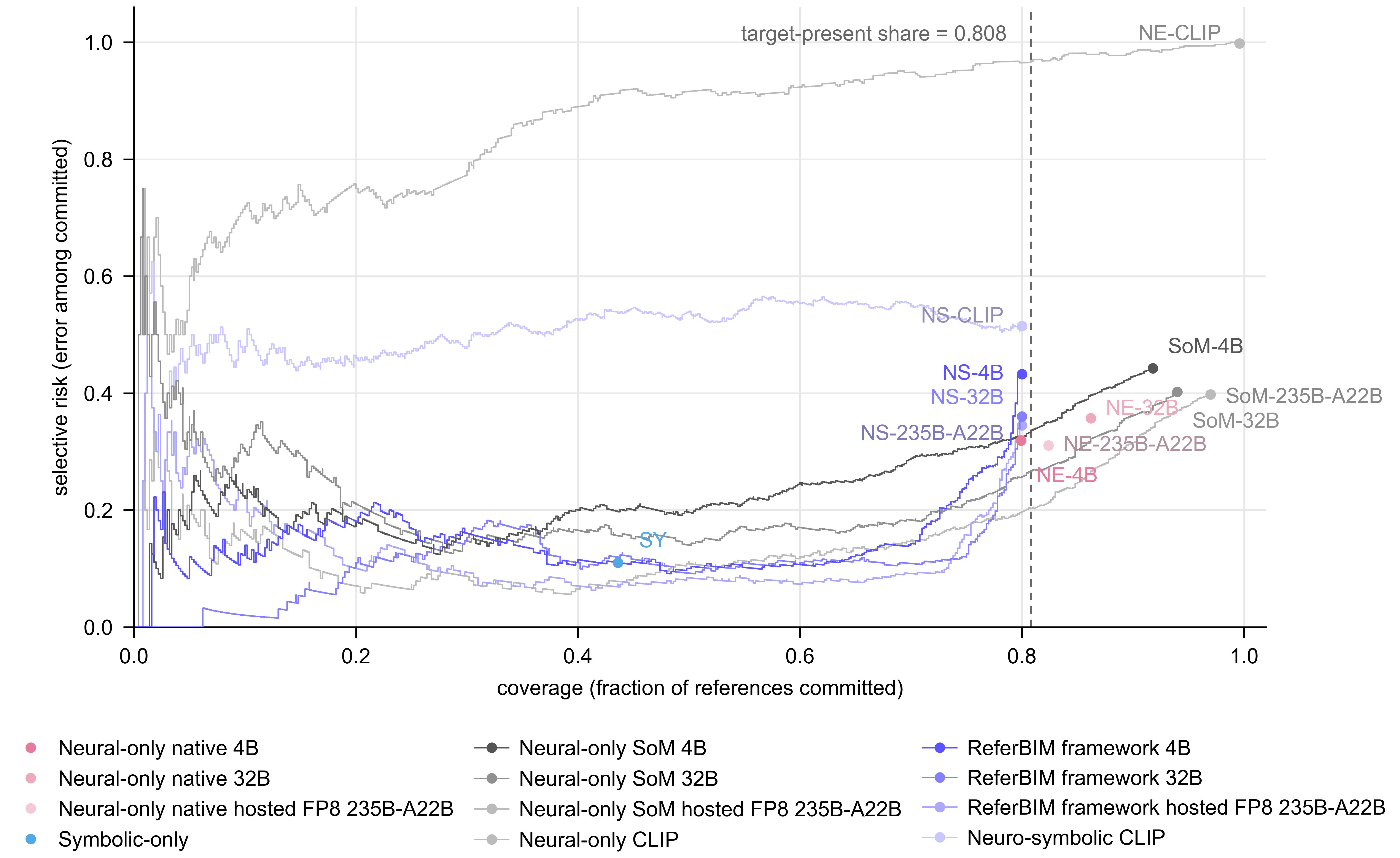}
\caption{Risk-coverage by condition on the 500 Test references. Curves trace selective risk as each confidence-bearing condition commits on a growing share of references, and single points mark conditions without a confidence score. On the curves, every candidate scoring at least the threshold is committed, also for singular references, so the ReferBIM framework curves end above their operating points in Table~\ref{tab:res:arms}. The dashed line marks the target-present share (404 of 500 references), beyond which further coverage requires commitments on zero-target references.}
\label{fig:res:riskcovvariants}
\end{figure}

The confidence comparison examines how error changes as confidence-bearing conditions commit on a larger share of the 500 Test references.
The three ReferBIM framework conditions follow similar low-risk trajectories and share the same maximum coverage (Figure~\ref{fig:res:riskcovvariants}).
The matched \emph{Neural-only SoM} conditions incur greater risk over most of the coverage range at 4B and 32B but over less than half of it at 235B-A22B, where \emph{Neural-only SoM} incurs lower risk below a coverage of 0.3.
Near a coverage of 0.8, the ReferBIM framework curves rise steeply because the threshold then admits several candidates for singular references.
At their operating points in Table~\ref{tab:res:arms}, the ReferBIM framework 4B and 32B configurations commit on 400 references with a selective risk of 0.158 and 0.138, lower than every \emph{Neural-only SoM} curve at that coverage.
The dashed line marks the 404 target-present references, so coverage beyond 0.808 necessarily requires commitments on zero-target references.
The shared coverage limit reflects the common symbolic candidate-formation boundary across the three ReferBIM framework scales.

\begin{figure}[pos=!htbp]
\centering
\includegraphics[width=\textwidth]{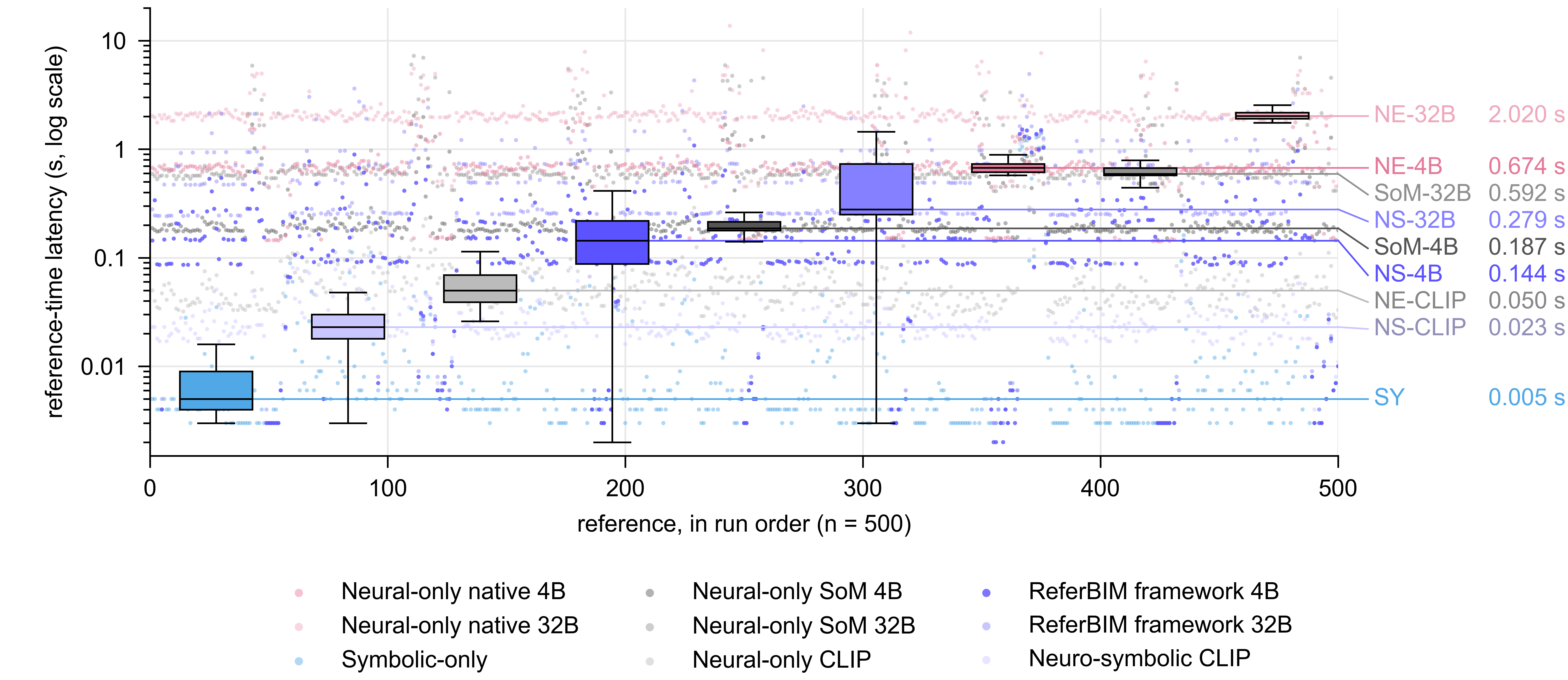}
\caption{Reference-time latency by condition. Labels give median latency, and boxes are ordered by mean latency.}
\label{fig:res:latency-profile}
\end{figure}

Under the downstream timing boundary defined in Section~\ref{sec:val:system-comparison-confidence-latency}, reference-time latency varies across the nine locally served conditions because they assess different numbers of candidates (Figure~\ref{fig:res:latency-profile}).
Within the matched visual-assessment families, mean latency decreases from 0.31 to 0.18 seconds at 4B, from 0.99 to 0.55 seconds at 32B, and from 0.07 to 0.05 seconds in the CLIP comparison.
On the same GPU, the ReferBIM framework 4B configuration reduces mean latency by 74.8\%, from 0.73 to 0.18 seconds, relative to native grounding.
At 32B, the ReferBIM framework is also faster than native grounding, at 0.55 versus 2.25 seconds.
Overall, the ReferBIM framework 4B and 32B configurations incur lower risk than \emph{Neural-only SoM} over most comparable coverage levels, and the ReferBIM framework has the lower mean latency in every locally served matched comparison.

\subsubsection{Annotated-program substitution}
\label{sec:res:gold}

Annotated-program substitution raises exact selection accuracy only from 0.860 to 0.874 and single-target accuracy from 0.877 to 0.889, while restoring the target-retention ceiling from 334 to all 341 single-target references, which recovers the seven targets previously unavailable before visual assessment.
Because the correct target survives candidate formation in the remaining 35 of the 42 incorrect single-target references under the calibration-free ReferBIM framework 4B condition, semantic parsing and program validation account for only a small share of the remaining errors.

\subsection{Experiment II: Selection and abstention evaluation}
\label{sec:res:calibrated-evaluation}

Experiment~II reports the calibrated outcomes of the ReferBIM framework 4B configuration, then confidence and latency, and finally source-model generalization and the conditions associated with weaker performance.

\subsubsection{Calibrated selection and abstention}
\label{sec:res:calibration-fit}
\label{sec:res:calibrated-performance}

Calibration yields $T=0.824$ at the mean negative log-likelihood minimum and $\tau=0.249$ as the lowest observed threshold meeting the 0.90 committed-accuracy criterion.
Because the threshold sweep excludes references that abstain before the confidence decision, 0.90 is a Calibration operating criterion rather than a Test guarantee.
At this fixed operating point, the ReferBIM framework matches the ground-truth target set for 415 of 500 Test references, giving an exact selection accuracy of 0.830.
Across the target regimes, exact selection accuracy is highest for zero-target references and lowest for complete multi-target recovery (Table~\ref{tab:res:deployed}a).

\begin{table}[pos=htbp]
\centering
\caption{Performance and reference-time latency at the calibrated operating point.}
\label{tab:res:deployed}
\scriptsize
\begin{tabular}{@{}lrll@{}}
\toprule
\multicolumn{4}{@{}l}{\textit{(a) Selection and abstention}} \\
Quantity & Value (0-1) & \multicolumn{2}{l}{Population} \\
\midrule
Exact selection accuracy & 0.830 & \multicolumn{2}{l}{415 of 500 Test references} \\
\midrule
Zero-target accuracy & 0.979 & \multicolumn{2}{l}{94 of 96 zero-target references (2 false acceptances)} \\
Single-target accuracy & 0.830 & \multicolumn{2}{l}{283 of 341 single-target references (35 false acceptances, 23 false rejections)} \\
Multi-target accuracy & 0.603 & \multicolumn{2}{l}{38 of 63 multi-target references (22 false acceptances, 3 false rejections)} \\
\midrule
Coverage & 0.732 & \multicolumn{2}{l}{437 zero- and single-target references} \\
Committed accuracy & 0.884 & \multicolumn{2}{l}{320 commitments among zero- and single-target references} \\
\midrule
\multicolumn{4}{@{}l}{\textit{(b) Median reference-time latency by visual-assessment path}} \\
Visual-assessment path & References ($N$) & Server GPU (s) & RTX 4060 Laptop GPU (s) \\
\midrule
None & 100 & 0.005 & 0.070 \\
Single candidate & 158 & 0.091 & 0.800 \\
Multiple candidates & 242 & 0.218 & 2.315 \\
\bottomrule
\end{tabular}
\par\vspace{2pt}
\begin{minipage}{\textwidth}
\raggedright
\scriptsize
Latency is for the local ReferBIM framework 4B configuration on the server GPU of Section~\ref{sec:val:configuration-resolution} and on an NVIDIA RTX 4060 Laptop GPU with 8\,GB memory.
\end{minipage}
\end{table}

Among multi-target references, 17 of the 22 non-exact commitments require one \texttt{GlobalId} insertion or deletion to match the ground-truth target set, four require two, and one requires three.
Across all committed multi-target sets, 23 ground-truth IFC element instances are missing and five extra IFC element instances are selected.
Most non-exact outcomes are therefore partial-set errors, with omissions more frequent than additions.

The two remaining zero-target references result in false acceptances.
In both cases, the visible ceiling is modeled as \texttt{IfcSlab}, whereas the reference ``the ceiling of this room'' is annotated against \texttt{IfcCovering}.
Across Test, the framework abstains 120 times, 100 of them before visual assessment, including 93 of the 94 correct zero-target abstentions.
The other 20 abstentions occur at the confidence decision, where they prevent four otherwise incorrect commitments, three wrong selections and one zero-target commitment, but also reject 16 otherwise correct target-present selections.

\subsubsection{Confidence and latency}
\label{sec:res:calibrated-confidence-latency}

Over the 437 zero- and single-target Test references, symbolic candidate formation stops 97 references before confidence scoring, limiting maximum coverage to 0.778.
The selected operating point commits on 164 of the 211 zero- and single-target Calibration references, giving coverage of 0.777 and committed accuracy of 0.902.
Applied unchanged to Test, it reaches coverage of 0.732 and committed accuracy of 0.884 (Table~\ref{tab:res:deployed}a), 4.5 and 1.8 percentage points lower, so committed accuracy falls below the Calibration criterion.

For the local ReferBIM framework 4B configuration, reference-time latency increases with the amount of visual assessment required (Table~\ref{tab:res:deployed}b).
Repeated candidate-level calls are therefore the principal source of reference-time latency in the evaluated local configuration.
To show the configuration on consumer hardware, the same Test run was repeated on an NVIDIA RTX 4060 Laptop GPU with 8\,GB memory, which preserves this ordering and reaches the same selection outcome for 498 of the 500 references.
On the server GPU, all three median path latencies remain below the 1-second scale of a cognitive operation, and the two shorter paths remain at or below the 100-millisecond scale of perceptual fusion.
On the laptop GPU, only the multi-candidate median of 2.3 seconds exceeds 1 second, while remaining within the 10-second scale of a unit task.
These values exclude the semantic-parser request (Section~\ref{sec:val:system-comparison-confidence-latency}).

\subsubsection{Source-model generalization and performance conditions}
\label{sec:res:reference-candidate-characteristics}

Across the nine unseen Test source models, exact selection accuracy ranges from 0.743 for Dental clinic to 0.917 for Sixty5 (Table~\ref{tab:res:projects}a).
The other seven models lie between 0.823 and 0.862.
The aggregate result is therefore not driven by a single high-performing source model, although the 17.4-percentage-point range indicates non-uniform performance across models.

\begin{table}[pos=htbp]
\centering
\caption{Calibrated performance by Test source model and by reference and candidate-set condition.}
\label{tab:res:projects}
\label{tab:res:reference-candidate-characteristics}
\scriptsize
\begin{tabular}{lrr}
\toprule
\multicolumn{3}{@{}l}{\textit{(a) Exact selection accuracy by source model}} \\
Source model & References ($N$) & Exact selection accuracy (0-1) \\
\midrule
Dental clinic & 70 & 0.743 \\
Fantasy residential building 1 & 62 & 0.823 \\
Fantasy office building 3 & 61 & 0.836 \\
Fantasy hotel 2 & 68 & 0.838 \\
FZK House & 45 & 0.844 \\
WBDG office & 65 & 0.846 \\
AC20 & 59 & 0.847 \\
Smiley West & 58 & 0.862 \\
Sixty5 & 12 & 0.917 \\
\bottomrule
\end{tabular}

\vspace{6pt}
\setlength{\tabcolsep}{4pt}
\begin{tabular}{@{}llrrrr@{}}
\toprule
\multicolumn{6}{@{}l}{\textit{(b) Accuracy across reference and candidate-set conditions}} \\
& & \multicolumn{2}{c}{Single-target} & \multicolumn{2}{c}{Multi-target} \\
\cmidrule(lr){3-4}\cmidrule(lr){5-6}
Factor & Condition & $N$ & Accuracy (0-1) & $N$ & Accuracy (0-1) \\
\midrule
View dependence & View-independent & 78 & 0.846 & 28 & 0.750 \\
& View-dependent & 263 & 0.825 & 35 & 0.486 \\
\addlinespace
Same-class distractor & None & 87 & 0.862 & 31 & 0.774 \\
& $\geq1$ & 254 & 0.819 & 32 & 0.438 \\
\addlinespace
Relational depth & $\geq1$ & 48 & 0.729 & 0 & - \\
\bottomrule
\end{tabular}
\end{table}

Multi-target accuracy falls by 26.4 percentage points for view-dependent references and by 33.7 percentage points when a same-class distractor is present. In contrast, the corresponding single-target differences are 2.1 and 4.3 percentage points (Table~\ref{tab:res:reference-candidate-characteristics}b).
No multi-target Test reference has positive relational depth, so depth is reported for single-target references only.
View dependence and same-class distraction therefore affect complete multi-target recovery far more than single-target selection.

The main empirical boundaries of the calibrated operating point are lower committed accuracy on Test than on Calibration and separate reductions in multi-target accuracy for view-dependent references and references with same-class distractors.

\section{Discussion}
\label{ch:discussion}

Taken together, the experiments show that symbolic candidate formation improves exact selection accuracy and reduces reference-time latency in matched comparisons, while the selection and abstention layer controls commitment across target regimes.
The extent to which visual assessment is required, however, depends on which parts of the reference can already be resolved from the IFC model and the active viewport.

\subsection{Role of BIM in visual grounding}
\label{sec:disc:selection}

For a reference such as "the leftmost window in the view," the IFC class identifies the windows and their projected positions determine which one appears leftmost. Since the renderer links each window to its \texttt{GlobalId}, the agent can evaluate both conditions for the same element even when the answer changes with the viewport. Excluding elements that do not satisfy these conditions reduces the likelihood of incorrect selection and the number of VLM calls.

In the controlled CLIP pair, restricting visual assessment to the symbolically formed candidates increases exact accuracy from 0.190 to 0.686.
Because the CLIP pair holds the visual model, candidate crops, and readout fixed, it more directly isolates candidate formation than the Qwen3-VL pairs, which compare complete system configurations.
Together, the matched comparisons (Table~\ref{tab:res:arms}) support symbolic candidate formation as a major contributor to the observed improvement and indicate that the improvement is not attributable to visual-model scale alone. Once an intended element has been excluded, however, subsequent visual assessment cannot recover it, regardless of the VLM scale.

\begin{figure}[pos=htbp]
\centering
\includegraphics[width=0.5\textwidth]{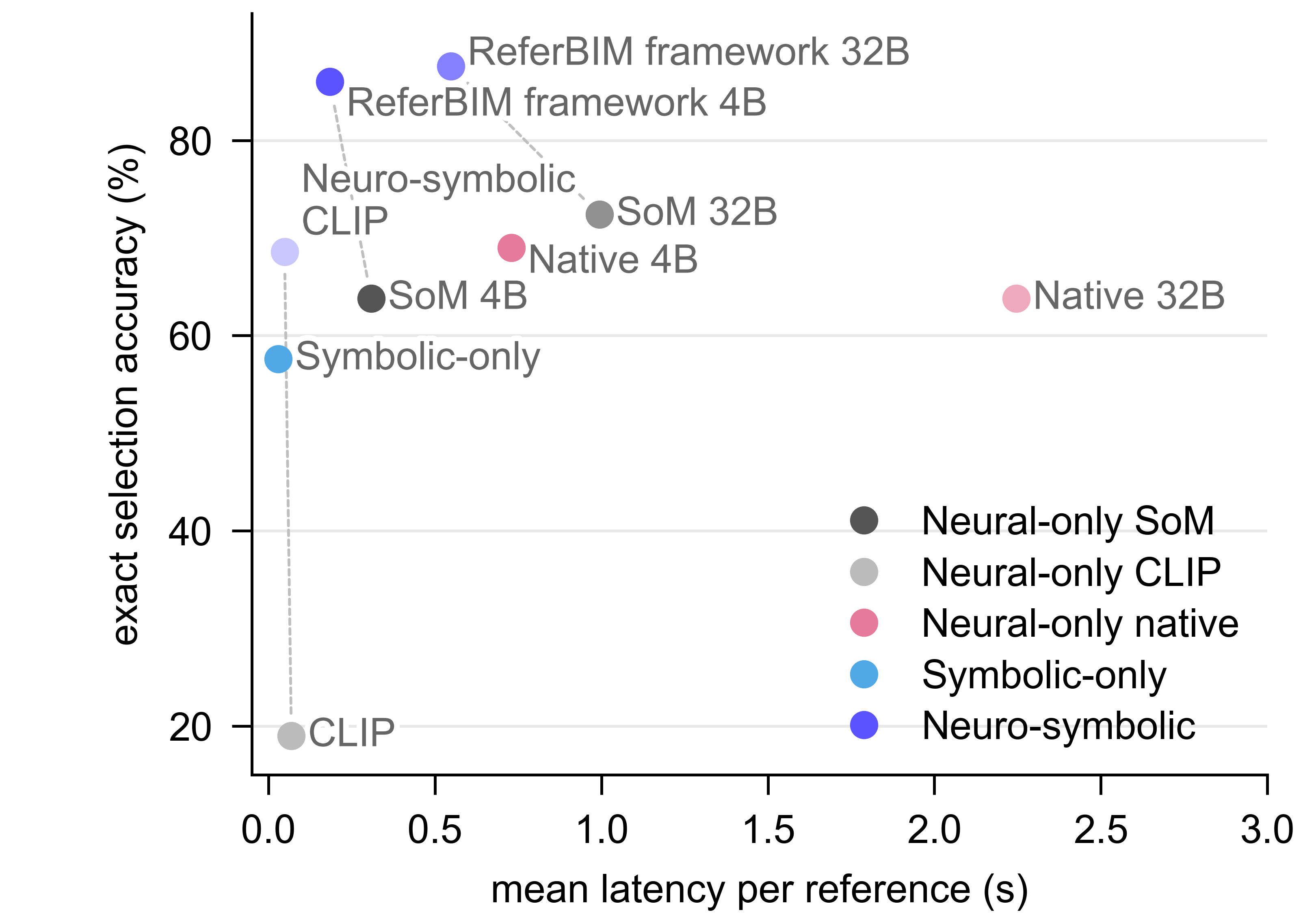}
\caption{Accuracy-latency comparison. Exact selection accuracy against mean reference-time latency for the locally served calibration-free conditions on Test. Dashed lines link each neuro-symbolic condition with its matched neural-only counterpart.}
\label{fig:disc:accuracy-latency}
\end{figure}

The advantage of symbolic candidate formation also extends to reference-time latency.
Mean latency is lower in all three locally served matched neuro-symbolic comparisons (dashed links in Figure~\ref{fig:disc:accuracy-latency}).
Relative to native grounding on the same GPU, the ReferBIM framework reduces mean latency by 74.8\% at 4B and also achieves lower latency at 32B.
The higher native 4B latency may partly reflect its autoregressive generation of a JSON coordinate sequence, whereas the ReferBIM framework obtains each candidate score from a first-token yes-or-no read, although the comparison does not isolate decoding cost from the other input and output differences.
Within this benchmark, the local 4B result further indicates that visual assessment can approach hosted accuracy without transmitting model-derived viewport imagery to a hosted VLM, although semantic parsing remains hosted.
These findings suggest that exploiting BIM information can reduce the computational demands of visual grounding while improving selection accuracy.

\subsection{Selection and abstention in BIM interaction}
\label{sec:disc:commitment}

In interactive BIM authoring, abstention also provides an opportunity for the agent to clarify the user's intent before executing a requested operation.
At the calibrated operating point, the ReferBIM framework correctly abstains on 94 of 96 zero-target references, but recovers only 60.3\% of multi-target sets exactly (Table~\ref{tab:res:deployed}). This contrast partly reflects what symbolic candidate formation can resolve before visual assessment.
For zero-target references, executable constraints reduce the candidate set to empty, accounting for 93 of the 94 correct abstentions (Section~\ref{sec:res:calibrated-performance}).
For single-target references, candidate formation retains the ground-truth target for 334 of 341 Test references (Section~\ref{sec:res:gold}), so most errors occur after candidate formation (Section~\ref{sec:disc:residual-errors}).
For multi-target references, every denoted element must pass independent confirmation.
Even when all selected elements are correct, a single omission makes the selection incomplete. Indeed, 17 of the 22 incorrect multi-target commitments differ from the ground-truth set by only one \texttt{GlobalId} (Section~\ref{sec:res:calibrated-performance}).
Since the framework applies a fixed threshold to each candidate independently, the resulting scores indicate how well individual elements match the reference but do not indicate whether the selection is complete.

For singular references, calibration allows the framework to abstain when the available evidence is insufficient.
On the Test split, the confidence threshold prevents four otherwise incorrect commitments but withholds 16 otherwise correct selections (Section~\ref{sec:res:calibrated-performance}).
The preferred threshold thus depends on the downstream operation.
Property retrieval may tolerate more commitments because users can inspect the returned information, whereas modification or deletion warrants a more conservative threshold because an incorrect \texttt{GlobalId} directs the operation to the wrong element.

The abstention type can also guide the user's subsequent interaction with the BIM agent. For example, \texttt{SchemaInfeasible} suggests checking the model content or rephrasing the reference, whereas \texttt{LowConfidence} suggests changing the view to better distinguish the remaining candidates.
Providing the reason for abstention may therefore help users resolve ambiguity without repeatedly reformulating the same request.

\subsection{Complementary roles of neural and symbolic reasoning}
\label{sec:disc:authority}

The ReferBIM framework combines neural and symbolic reasoning to resolve different aspects of a referring expression.
The LLM parses the open-ended reference, and symbolic execution over the VCSG forms the candidate set. The VLM then assesses cues that are difficult to express as executable constraints, such as appearance, function, and colloquial naming, while explicit decision rules determine whether to commit.
The symbolic-only condition shows what visual assessment adds to this division (Table~\ref{tab:res:arms}).
Adding visual assessment nearly doubles single-target accuracy (0.449 to 0.877) but leaves zero-target accuracy almost unchanged (0.979 versus 0.969) and does not raise multi-target accuracy (0.651 versus 0.603).
Because the two conditions also use different decision rules, this comparison does not isolate the contribution of the VLM alone.
Visual assessment therefore appears to contribute mainly to choosing among several candidates for a singular reference, whereas zero-target abstention comes mainly from candidate formation.

The benefits of symbolic reasoning persist across the evaluated VLM scales.
In the neural-only Set-of-Mark conditions, single-target accuracy rises from 0.751 at 4B to 0.853 at 235B-A22B, but zero-target accuracy does not improve, and native grounding shows no consistent zero-target trend.
Increasing the VLM scale may therefore improve the identification of existing targets without necessarily improving the ability to recognize the absence.
Across the ReferBIM framework conditions, exact selection accuracy varies only from 0.860 to 0.894, suggesting that exploiting explicit BIM information may reduce the dependence of selection accuracy on VLM scale. However, the evaluated configurations also differ in weight precision and serving environment (Section~\ref{sec:disc:limits}).

Exploiting explicit BIM information may also reduce the need for task-specific training.
The ReferBIM framework uses 250 Development and 250 Calibration references to fix its configuration and decision parameters, whereas the task-trained methods in Table~\ref{tab:related:3dvg-supervision} use 38,495-83,572 paired annotations for model training.
IFC identities, attributes, relations, and viewport geometry provide information that would otherwise need to be inferred from visual observations.
This finding suggests that future BIM agents may benefit from exploiting the knowledge already encoded in BIM to reduce their dependence on large, task-specific training datasets.

\subsection{Remaining challenges in view-conditioned BIM element selection}
\label{sec:disc:residual-errors}

Distinguishing the intended element from the remaining candidates is a major challenge in single-target selection. In the calibration-free ReferBIM framework 4B condition, the ground-truth target survives candidate formation in 35 of the 42 incorrect single-target references.
Annotated-program substitution restores only seven target \texttt{GlobalId}s and raises exact selection accuracy by 1.4 percentage points (Section~\ref{sec:res:gold}).
These results suggest that further improvements in semantic parsing alone would have a limited effect on selection accuracy. Even when the referring expression is correctly translated into executable constraints, several elements may satisfy the same conditions and exhibit similar visual characteristics in the viewport.

Another challenge arises from discrepancies between how users refer to building elements and how these elements are represented in BIM.
In two zero-target false acceptances, the element referred to as ``the ceiling of this room'' was modeled as an \texttt{IfcSlab} instead of an \texttt{IfcCovering} (Section~\ref{sec:res:calibrated-performance}).
These cases are errors under the benchmark's class-linked ground truth.
However, the appropriate IFC element may also depend on the intended operation. For example, the underside of an \texttt{IfcSlab} may be relevant when measuring the clear height of a room, whereas modifying the ceiling finish may require an \texttt{IfcCovering}
Considering the downstream operation alongside the referring expression may therefore help resolve such ambiguities.

Recovering the complete set of intended elements remains particularly challenging when multiple similar elements are present in the viewport. At the calibrated operating point, view dependence and same-class distractors are associated with much larger accuracy reductions for multi-target than single-target references (Table~\ref{tab:res:reference-candidate-characteristics}b).
These groupings are observational, and IFC class only approximates visual similarity, so they do not establish a causal effect of either factor.
The Dental clinic model illustrates this difficulty. It contains repeated glazed storefront curtain walls, and six of its eight multi-target references are non-exact, whereas the framework correctly abstains on all 12 zero-target references.
Three of these six end with an empty candidate set and three with an incomplete selection.
The latter is particularly problematic for batch authoring operations because an incomplete selection may still appear plausible to the user. Highlighting the selected elements allows users to identify unintended inclusions, while omitted elements remain visually indistinguishable from intentionally excluded elements.

\subsection{Limitations and future work}
\label{sec:disc:limits}
Although the proposed ReferBIM framework demonstrated improvements in view-conditioned
BIM element selection, there are several limitations. 

First, the ability of the ReferBIM framework to maintain selection accuracy across different BIM models remains insufficiently established.
Calibrated accuracy varies across the nine held-out Test source models (Table~\ref{tab:res:projects}a).
However, the extent to which differences in semantic classification, spatial relationships, and geometric complexity affect symbolic candidate formation and visual assessment has not been systematically examined.
Further evaluation should investigate the effects of these model characteristics on selection accuracy using more diverse model and discipline sources.

Second, the evaluation of the ReferBIM framework remains limited in terms of the complexity of referring expressions.
While ifc-bench-VG covers reference types commonly addressed in conventional visual grounding benchmarks, recent studies have increasingly focused on references that require compositional and multi-step relational reasoning \cite{Dong2026RefAdv,Gao2026ReferFlow}.

Such relational mechanisms are lightly exercised in the current benchmark, with 65 of the 500 Test references at depth $\geq1$, only six executions of \texttt{traverse}, and no executable containment relations for storey or room scopes.
Further evaluation should examine how the number and types of relational steps affect selection accuracy by extending the benchmark to include more complex relational references.

Third, the current abstention mechanism does not account for uncertainty at the set level for plural references.
While the temperature and commit threshold are calibrated for zero- and single-target references, plural references use a fixed per-element confirmation threshold.
Consequently, confidence in individual element selections does not necessarily indicate that all intended elements have been selected or that irrelevant elements have been excluded.
Future work should investigate set-level confidence estimation and calibration to determine whether a selected set satisfies the user's reference.

Finally, the effectiveness of the ReferBIM framework in facilitating BIM authoring remains to be evaluated.
The study measures reference-time technical selection rather than end-to-end authoring-tool interaction.
Reported latency covers only the grounding pathway and excludes the hosted semantic-parser request (Section~\ref{sec:val:system-comparison-confidence-latency}).
Further research should therefore examine whether the improvements in selection accuracy and grounding latency translate into improvements in authoring efficiency, considering end-to-end response time, user effort, error recovery, and whether users
can act on abstention reasons.
To facilitate the integration of the ReferBIM framework into existing BIM workflows, future work should also examine BIM Collaboration Format (BCF) interoperability by reconstructing viewport context from a BCF viewpoint and writing committed \texttt{GlobalId}s back as selected components \cite{buildingSMART2021BCFXML}.

\section{Conclusion}
\label{ch:conclusion}

To address the mismatch between users' viewport-based references and the IFC identities required by downstream BIM operations, this research (1) formalizes view-conditioned BIM element selection as returning zero, one, or multiple \texttt{GlobalId}s or abstaining, (2) develops the ReferBIM framework, a four-stage, training-free neuro-symbolic framework that assigns semantic parsing, symbolic candidate formation, neural visual assessment, and commitment to distinct computational mechanisms, and (3) introduces ifc-bench-VG, a 1,000-reference visual-grounding benchmark for BIM spanning 15 IFC models.

The ReferBIM framework improves calibration-free exact selection accuracy over native VLM grounding at every evaluated VLM scale, including the local 4B configuration, with gains of 17.0-23.8 percentage points.
The matched Set-of-Mark and CLIP comparisons identify symbolic candidate formation as a major source of this advantage and show lower reference-time latency in every matched comparison.
In the local 4B condition, visual assessment also supports data locality for BIM-derived viewport imagery, which is not transmitted to hosted VLM interfaces.
After calibration, the ReferBIM framework achieves 83.0\% exact selection accuracy and abstains on 94 of 96 zero-target references.
The transferred operating point yields 88.4\% accuracy among zero- and single-target commitments, below the 90\% Calibration criterion, while complete multi-target recovery remains the principal limitation under residual visual ambiguity.

Together, these findings show that view-conditioned BIM element selection is not solely a perception problem but a problem of allocating authority among heterogeneous evidence sources.
Executable BIM and viewport constraints form the candidate set and preserve authoritative IFC element identity, pretrained neural models interpret language and resolve residual visual ambiguity, and decision rules conditioned on grammatical number govern commitment.
Within the held-out, model-disjoint Test models of ifc-bench-VG, this division of authority enables the ReferBIM framework to use a small local 4B VLM to achieve higher calibration-free exact selection accuracy than every evaluated neural-only configuration, including those using larger VLMs.
The same division also reduces reference-time latency in matched local comparisons and supports structural abstention before downstream BIM operations.

In a BIM authoring environment, a designer can identify an element by where it appears in the current view, while an agent must identify that same element in the model before it can retrieve information or make a change. The ReferBIM framework connects the designer’s egocentric perspective with allocentric BIM data, allowing the agent to interpret a reference in the context in which the designer made it. This is a step toward BIM authoring environments in which designers can describe what they see and agents can act on the BIM elements they refer to.

\section*{CRediT authorship contribution statement}

\textbf{M.-J. Hsieh:} Conceptualization, Data curation, Formal analysis, Investigation, Methodology, Project administration, Software, Validation, Visualization, Writing - original draft, Writing - review \& editing.
\textbf{S. Jang:} Conceptualization, Funding acquisition, Methodology, Supervision, Validation, Writing - review \& editing.
\textbf{S. Hellin:} Data curation, Formal analysis, Validation, Writing - review \& editing.
\textbf{P.-Y. Wu:} Conceptualization, Writing - review \& editing.
\textbf{A. Borrmann:} Conceptualization, Writing - review \& editing.

\section*{Declaration of competing interest}

The authors declare that they have no known competing financial interests or personal relationships that could have appeared to influence the work reported in this paper.

\section*{Data availability}
The ifc-bench-VG benchmark and its documentation are publicly available at \url{https://huggingface.co/datasets/ifc-bench/ifc-bench-VG}.
The accompanying code will be made publicly available before publication.
Benchmark annotations, schema, metadata, and documentation are licensed under CC BY 4.0.
Each IFC source model and its rendered derivatives retain the project-specific license identified in the repository.

\section*{Declaration of generative AI and AI-assisted technologies in the manuscript preparation process}
During the preparation of this work the authors used Anthropic's Claude Code for agentic programming and OpenAI's ChatGPT to improve the language of the manuscript.
After using these tools, the authors reviewed and edited the content as needed and take full responsibility for the content of the published article.

\section*{Acknowledgments}

This research was supported by the Georg Nemetschek Institute (GNI) at the Technical University of Munich and the National Research Foundation of Korea (NRF) grant funded by the Ministry of Science and ICT (Grant RS-2025-00522484).

\bibliographystyle{cas-model2-names}
\bibliography{references}

\clearpage
\addtocounter{page}{-1}
\end{document}


\let\WriteBookmarks\relax
\def\floatpagepagefraction{1}
\def\textpagefraction{.001}

\shorttitle{Neuro-Symbolic BIM Element Selection}
\shortauthors{Hsieh et al.}

\title[mode=title]{Supplementary material for: Neuro-Symbolic AI-Augmented BIM Framework for View-Conditioned Element Selection}

\author[1,3,4]{Meng-Ju Hsieh}[orcid=0009-0008-3183-1495]
\ead{M.J.Hsieh@tudelft.nl}
\author[1,2]{Suhyung Jang}[orcid=0000-0001-8289-0657]
\cormark[1]
\ead{suhyung.jang@tum.de}
\author[1,2]{Sylvain Hellin}[orcid=0009-0009-9782-5853]
\ead{sylvain.hellin@tum.de}
\author[3]{Pei-Yu Wu}[orcid=0000-0002-2178-5391]
\ead{P.Y.Wu@tudelft.nl}
\author[1,2]{Andr{\'e} Borrmann}[orcid=0000-0003-2088-7254]
\ead{andre.borrmann@tum.de}
\cortext[1]{Corresponding author}
\affiliation[1]{organization={Chair of Computing in Civil and Building Engineering},
  addressline={Technical University of Munich, Arcisstrasse 21},
  postcode={80333}, city={Munich}, country={Germany}}
\affiliation[2]{organization={TUM Georg Nemetschek Institute},
  addressline={Technical University of Munich, Arcisstrasse 21},
  postcode={80333}, city={Munich}, country={Germany}}
\affiliation[3]{organization={Department of Architectural Engineering and Technology, Faculty of Architecture and the Built Environment},
  addressline={Delft University of Technology, Julianalaan 134},
  postcode={2628 BL}, city={Delft}, country={The Netherlands}}

\affiliation[4]{organization={Department of Software Technology, Faculty of Electrical Engineering, Mathematics and Computer Science},
  addressline={Delft University of Technology, Van Mourik Broekmanweg 6},
  postcode={2628 XE}, city={Delft}, country={The Netherlands}}

\begin{abstract}
This supplementary material provides the complete prompt material and parser examples of the ReferBIM framework (Section S1) and the design and results of the formative language survey, together with the reference-language statistics of ifc-bench-VG (Section S2).
\end{abstract}

\maketitle

\makeatletter
\renewcommand\thesection{S\arabic{section}}
\renewcommand\thetable{S\arabic{table}}
\renewcommand\thefigure{S\arabic{figure}}
\renewcommand\thelstlisting{S\arabic{lstlisting}}
\makeatother
\section{Prompt templates and parser examples}
\label{app:prompts}

\lstdefinestyle{prompt}{
  basicstyle=\ttfamily\footnotesize,
  backgroundcolor=\color{black!4},
  frame=single,
  framerule=0.3pt,
  rulecolor=\color{black!25},
  numbers=none,
  keywords={},
  keywordstyle={},
  mathescape=false,
  breaklines=true,
  breakatwhitespace=true,
  columns=fullflexible,
  keepspaces=true,
  showstringspaces=false,
  captionpos=t,
  xleftmargin=0pt,
  xrightmargin=0pt,
  framexleftmargin=6pt,
  framexrightmargin=6pt,
  framextopmargin=5pt,
  framexbottommargin=5pt,
  aboveskip=0.8em,
  belowskip=0.8em
}

This section reports the complete fixed prompt material used by the evaluated pipeline.
It includes the semantic-parser system prompt and JavaScript Object Notation (JSON) output format, 23 hand-authored examples, the dynamic parser-input template, the five marker-based VLM question templates, and the native point-grounding prompt.
The parser examples were developed on the Development split.
None contains a reference, target, or program from Calibration or Test.
Model selection, inference settings, and score processing are reported in Section 3 of the main article.

\subsection{Semantic-parser prompt}
\label{app:prompts:parser}

The parser receives the following system prompt, followed by the fixed examples and one scene-specific user message.

\begin{lstlisting}[style=prompt,caption={Semantic-parser system prompt.},label={lst:app:parser-system}]
You are a BIM query parser. Convert the user's natural-language query about a building scene into a JSON program using the BIM-DSL operations below.

## Operations

- scene() -> all visible elements
- filter_class(x, type) -> elements matching IFC class (use standard names like IfcWall, IfcWindow, IfcDoor, IfcBeam, IfcColumn, IfcSlab, IfcStair, etc.)
- relate(targets, refs, rel) -> targets with viewport spatial relation to refs
  Relations: above, below, left_of, right_of, behind, in_front_of, touches
- traverse(x, edge) -> follow IFC structural edges
  Edges: aggregates (an assembly -> its parts), part_of (a part -> its assembly),
  voids (a WALL -> the doors/windows hosted in it), fills (a door/window -> its host WALL)
- filter_property(x, pset, prop, val) -> elements where a PropertySet entry matches (e.g. pset="Pset_WallCommon", prop="IsExternal", val=True)
- filter_property(x, prop, val) -> elements where a top-level node attribute matches. The only allowed attribute: is_transparent (True for IfcWindow, IfcCurtainWall, and any glass/glazing/perforated element).
- filter_property_numeric(x, pset, prop, op_cmp, val) -> numeric comparison (op_cmp: gt, lt, eq, gte, lte)
- spatial(x, pred) -> ordinal/superlative pick from x (pred: leftmost, rightmost, topmost, bottommost, closest, farthest)
- partially_visible(x, val) -> elements that are only partly visible because something covers part of them (e.g. "the half-hidden window"). val is the maximum visible fraction, a ratio in (0, 1]; omit it to mean any partial cover.

## Key distinction
- "above/below/next to/in front of/behind" -> use relate (viewport spatial)
- Depth is ONE relation: "in front of X" / "behind X" / "hidden behind / blocked by / covered by X" all use relate with rel="in_front_of" or "behind", whether X is transparent (see-through, target stays visible) or opaque (target partly covered). The occluder's material does not change the relation.
- ONE exception: a bare "behind/through the glass / the window / the glass wall / the curtain wall" on a target the speaker plainly sees is transparent-fabric FRAMING ("I am looking through the glazing"), not a discriminative relation - drop it like a visual-only cue and keep the class filter. Occlusion wording ("hidden/blocked/covered by the glass") stays relate even when the occluder is glass.
- "half hidden / partly covered / only partly visible" -> use partially_visible
- "in/on/part of/belongs to/opening in" the wall -> use traverse (IFC structural hosting).
  Direction matters: "the door/window IN or ON the wall" = traverse(filter IfcWall, voids)
  then filter the opening class; "the wall that HAS/HOSTS a door" = traverse(filter IfcDoor,
  fills) then filter IfcWall. NEVER chain voids then fills (or fills then voids): a round-trip
  returns to the starting class and yields an empty set.

## Visual-only cues
Four kinds of cue are NOT expressible in the DSL - the scene graph carries no attribute or edge for them:
- appearance: colour, finish, material look ("green", "red", "dark", "shiny")
- absolute screen position ("in the center of the view", "in the corner")
- apparent on-screen size ("the largest one on screen", "the big one")
- graded proximity ("close to", "near", "not far from") - vague by nature, no threshold edge exists
OMIT these words: narrow only by IFC class, geometry, topology, or IFC properties, and leave the visual discrimination to the downstream visual model. Never emit a filter_property, spatial, or relate for a visual-only cue (e.g. "the green slab" -> filter on IfcSlab only, dropping "green"; "the door in the center of the view" -> filter on IfcDoor only; "the column close to the door" -> filter on IfcColumn only). Two contrasts: edge-of-set superlatives ("leftmost", "closest") ARE expressible via spatial; crisp adjacency ("next to", "adjacent to", "touching") IS expressible via relate with rel="touches". Do NOT map graded proximity onto touches - pixel adjacency is stricter than "close to" and would wrongly empty the candidate set.

## Scoped superlatives
A superlative is expressible ONLY when it ranges over the bare class ("the leftmost door" = leftmost of ALL doors). When the noun phrase is narrowed by a cue the DSL cannot express, the superlative ranks inside that narrowed subset - and spatial() would rank the whole class and select the wrong element, silently dropping the true target. In that case drop the superlative TOGETHER WITH the inexpressible cue and keep the class filter. This applies when the phrase carries:
- a visual modifier: "the leftmost GLASS door", "the nearest SMALL YELLOW chair" -> filter the class only
- a room/storey scope: "the left window IN THE RIGHT ROOM", "the rightmost window ON THE SECOND FLOOR" -> filter the class only
- a corner compound spatial() has no pred for: "the window FARTHEST TO THE BOTTOM LEFT", "the TOP AND LEFT most window" -> filter the class only
- a state the graph does not carry: "the leftmost COMPLETE door", "the rightmost CUT wall" -> filter the class only
A superlative next to an expressible relation keeps the relation and drops only the ranking: "the left wall BEHIND THE DOOR" -> relate(IfcWall, IfcDoor, "behind"), no spatial.

## Properties
Only emit filter_property / filter_property_numeric with a (pset, prop) pair listed under "Available properties" in the scene context. NEVER invent property names. If a descriptive word (e.g. "skylight", "rooftop", "fire-rated") has no matching real property, treat it as a visual cue and drop it (let the visual model handle it) rather than guessing a property that may not be populated.

## Output format
Return ONLY a JSON object representing the AST. No explanation.
\end{lstlisting}

\subsubsection*{Scene-context template}

The final parser message instantiates the following template.
The property-set and property lines are omitted when the corresponding lists are empty.

\begin{lstlisting}[style=prompt,caption={Scene-context user-message template.},label={lst:app:parser-context}]
Scene context:
Visible IFC classes: {visible IFC classes}
Available relations: {available relations}
Number of elements: {number of elements}
Available property sets: {available property sets}
Available properties: {property set: properties; ...}

Query: {reference}
\end{lstlisting}

\subsubsection*{Hand-authored examples}

Table~\ref{tab:app:parser-examples} gives the complete fixed example set.
Programs are written in applicative form for compactness.
The parser emits and the executor consumes the equivalent JSON abstract syntax tree.
Class-only programs teach the parser to leave unsupported visual cues to the VLM rather than inventing symbolic predicates.

\begingroup
\scriptsize
\begin{longtable}{>{\raggedright\arraybackslash}p{0.32\textwidth}>{\raggedright\arraybackslash}p{0.62\textwidth}}
\caption{Hand-authored semantic-parser examples.}\label{tab:app:parser-examples}\\
\toprule
Reference & Program \\
\midrule
\endfirsthead
\multicolumn{2}{l}{Table~\thetable\ (continued)}\\
\toprule
Reference & Program \\
\midrule
\endhead
``the wall'' & \texttt{filter\_class(scene(), type='IfcWall')} \\
``the green slab'' & \texttt{filter\_class(scene(), type='IfcSlab')} \\
``the door in the center of the view'' & \texttt{filter\_class(scene(), type='IfcDoor')} \\
``the column close to the door'' & \texttt{filter\_class(scene(), type='IfcColumn')} \\
``the column behind the glass'' & \texttt{filter\_class(scene(), type='IfcColumn')} \\
``the chair hidden behind the glass wall'' & \texttt{relate(filter\_class(scene(), type='IfcFurniture'), filter\_class(scene(), type='IfcCurtainWall'), rel='behind')} \\
``the window above the door'' & \texttt{relate(filter\_class(scene(), type='IfcWindow'), filter\_class(scene(), type='IfcDoor'), rel='above')} \\
``the slab below the window'' & \texttt{relate(filter\_class(scene(), type='IfcSlab'), filter\_class(scene(), type='IfcWindow'), rel='below')} \\
``the door to the left of the window'' & \texttt{relate(filter\_class(scene(), type='IfcDoor'), filter\_class(scene(), type='IfcWindow'), rel='left\_of')} \\
``the slab next to the beam'' & \texttt{relate(filter\_class(scene(), type='IfcSlab'), filter\_class(scene(), type='IfcBeam'), rel='touches')} \\
``the window in that wall'' & \texttt{filter\_class(traverse(filter\_class(scene(), type='IfcWall'), edge='voids'), type='IfcWindow')} \\
``the wall that has a door on it'' & \texttt{filter\_class(traverse(filter\_class(scene(), type='IfcDoor'), edge='fills'), type='IfcWall')} \\
``the parts of that stair'' & \texttt{traverse(filter\_class(scene(), type='IfcStair'), edge='aggregates')} \\
``the door on the left'' & \texttt{spatial(filter\_class(scene(), type='IfcDoor'), pred='leftmost')} \\
``the closest column'' & \texttt{spatial(filter\_class(scene(), type='IfcColumn'), pred='closest')} \\
``the leftmost glass door'' & \texttt{filter\_class(scene(), type='IfcDoor')} \\
``the left window in the right room'' & \texttt{filter\_class(scene(), type='IfcWindow')} \\
``the external wall'' & \texttt{filter\_property(filter\_class(scene(), type='IfcWall'), pset='Pset\_WallCommon', prop='IsExternal', val=True)} \\
``the cabinet behind the window'' & \texttt{relate(filter\_class(scene(), type='IfcFurniture'), filter\_property(scene(), prop='is\_transparent', val=True), rel='behind')} \\
``the column visible through the glass'' & \texttt{relate(filter\_class(scene(), type='IfcColumn'), filter\_property(scene(), prop='is\_transparent', val=True), rel='behind')} \\
``the wall hidden behind the column'' & \texttt{relate(filter\_class(scene(), type='IfcWall'), filter\_class(scene(), type='IfcColumn'), rel='behind')} \\
``the column behind the beam'' & \texttt{relate(filter\_class(scene(), type='IfcColumn'), filter\_class(scene(), type='IfcBeam'), rel='behind')} \\
``the half-hidden window'' & \texttt{partially\_visible(filter\_class(scene(), type='IfcWindow'), val=0.8)} \\
\bottomrule
\end{longtable}
\endgroup

\subsection[VLM question templates]{VLM question templates}
\label{app:prompts:ranking}

The visual-assessment conditions use two prompt families.
The ReferBIM framework asks one binary question per candidate, whereas the nomination controls ask the model to return one marker or a set of markers directly.
Curly-braced fields in Table~\ref{tab:app:vlm-prompts} are populated from the marked candidate set, IFC metadata, and the reference.
The model is asked for no rationale.
The binary routes read the first-position \texttt{yes}/\texttt{no} token probabilities as defined in Section 3.4 of the main article.
The nomination routes parse the returned marker number or numbers.

\begin{table}[pos=htbp]
\centering
\caption{VLM templates by decision case.}
\label{tab:app:vlm-prompts}
\scriptsize
\begin{tabularx}{\textwidth}{>{\raggedright\arraybackslash}p{3.2cm}>{\raggedright\arraybackslash}X}
\toprule
Decision case & Exact text template \\
\midrule
\multicolumn{2}{@{}l}{\textit{Binary assessment}} \\
\addlinespace[2pt]
Multiple singular candidates &
\texttt{The image is a building-model viewport with numbered markers (\{labels\}). Per-marker IFC class: \{label-class lines\} Is marker \{label\} \char34\{reference\}\char34? Answer with only yes or no.} \\
Singleton candidate &
\texttt{The image is a building-model viewport with one numbered marker (\{label\}). Marker \{label\} is an \{IFC class\}. Is marker \{label\} \char34\{reference\}\char34? Answer with only yes or no.} \\
Plural reference &
\texttt{The image is a building-model viewport with \{number of markers\} numbered markers. Marker \{label\} is an \{IFC class\}. The reference \char34\{reference\}\char34{} refers to a set of elements. Is marker \{label\} one of the referred elements? Answer with only yes or no.} \\
\addlinespace[3pt]
\multicolumn{2}{@{}l}{\textit{Nomination}} \\
\addlinespace[2pt]
Singular nomination &
\texttt{The image is a building-model viewport with numbered markers (\{labels\}). Per-marker IFC class: \{label-class lines\} Which marker is \char34\{reference\}\char34? Answer with only the marker number.} \\
Plural nomination &
\texttt{The image is a building-model viewport with numbered markers (\{labels\}). Per-marker IFC class: \{label-class lines\} Which markers are \char34\{reference\}\char34? Answer with only the marker numbers, separated by commas.} \\
\bottomrule
\end{tabularx}
\end{table}

\subsubsection*{Native point-grounding prompt}

The \emph{neural-only native} conditions use the same prompt for zero-target, single-target, and multi-target references.

\begin{lstlisting}[
  style=prompt,
  caption={Native point-grounding prompt.},
  label={lst:app:native-grounding}
]
The image is a building-model viewport. Locate every building element referred to by "<reference>" with points. Report their point coordinates in JSON format like this: [{"point_2d": [x, y], "label": "<reference>"}].
\end{lstlisting}

\subsubsection*{Condition details}

The neural-only native conditions instruct Qwen3-VL to return a JavaScript Object Notation (JSON) list of \texttt{point\_2d} locations in its documented relative \(0\text{--}1000\) coordinate frame (Listing~\ref{lst:app:native-grounding}).
Each location \((x,y)\) is converted to the corresponding viewport pixel, and the renderer-derived object-index maps associate that pixel with a markable IFC \texttt{GlobalId}.
For singular references, the first resolved element is selected, and for plural references, the set of distinct resolved elements is returned.
An empty list or a prose response is treated as abstention, whereas a location that resolves to no markable element is graded as an incorrect commitment.
This family was added after the original experimental chain, and its prompt, coordinate-association rule, and grading procedure were fixed on the Development split before it was run on Test.

In the CLIP conditions (Radford et al., 2021, cited in the main article), each candidate $e$ is represented by a bounding-box crop enlarged by 10\%, and its similarity to reference $r$ is compared with the fixed negative text $r^{-}={}$``another part of the building.''
If $s$ is CLIP's scaled image-text similarity, the per-element relevance score is
\[
p_{\mathrm{CLIP}}(e\mid r)=
\frac{\exp s(e,r)}{\exp s(e,r)+\exp s(e,r^{-})},
\]
applied independently to every crop.
A singular reference selects the highest-scoring element, while a plural reference returns all elements above $\theta=0.50$.

\section{Formative language survey and benchmark reference language}
\label{app:survey}

\begin{figure}[pos=htbp]
\centering
\includegraphics[width=0.8\textwidth]{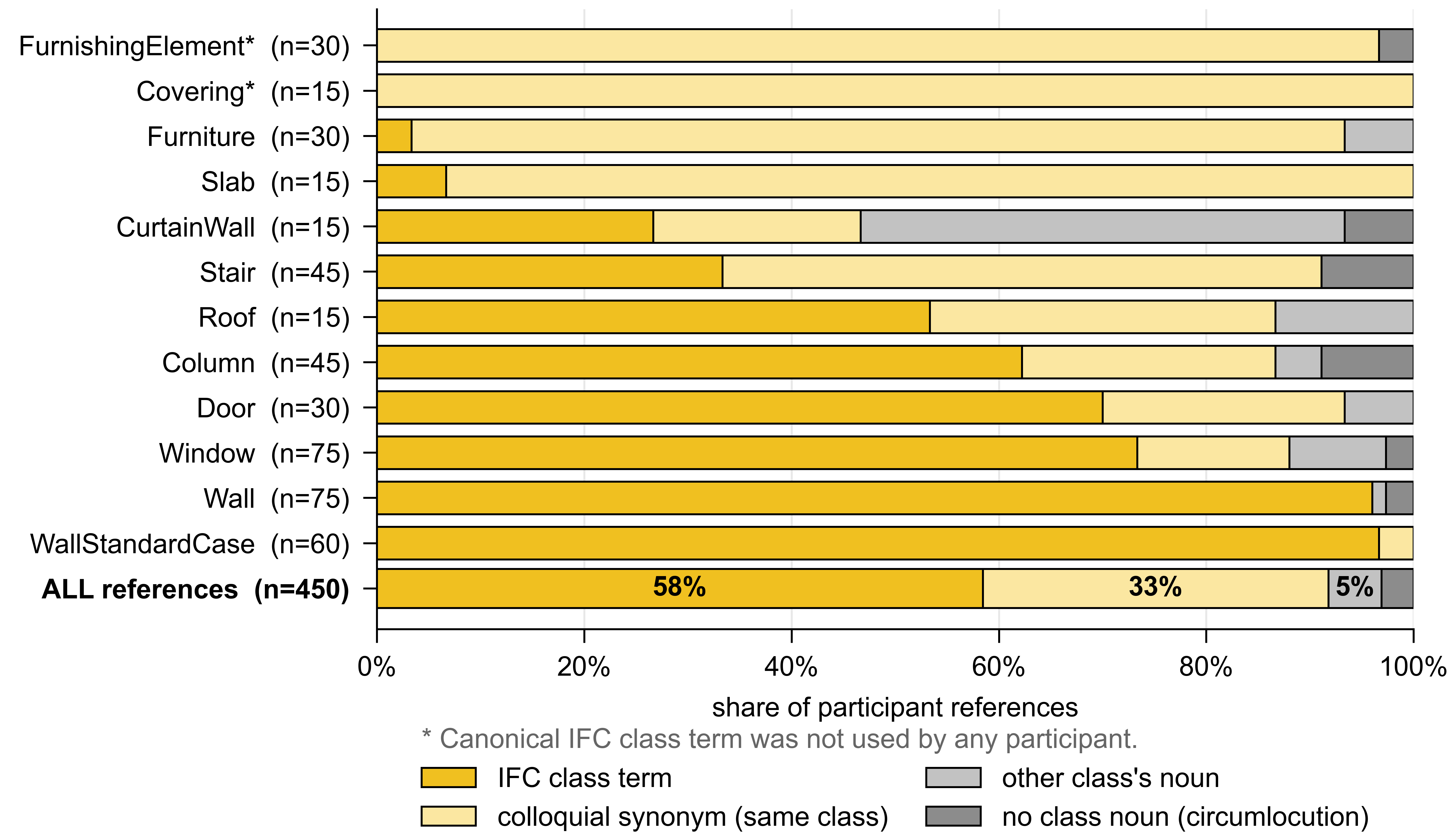}
\caption{Class naming in the formative survey.}
\label{fig:data:survey-naming}
\end{figure}

The survey checked whether the language used to author ifc-bench-VG resembled participant references.
Fifteen participants with an AEC background, two with under one year of BIM experience, seven with one to five years, and six with over five years, each wrote one natural English expression for the target in each of 30 frozen Development screenshots, yielding $30\times15=450$ expressions.
Each screenshot showed one red-outlined target (Listing~\ref{lst:app:survey-instructions}).
Under applicable TUM guidance, this non-medical formative survey did not require formal ethics review.
Participation was voluntary, submission constituted consent, and no identifying data were requested or stored.
Across the 450 expressions, 58\% used the IFC class term, 33\% a colloquial synonym of the same class, and the remainder either another class's noun or no class noun (Figure~\ref{fig:data:survey-naming}).

\begin{lstlisting}[style=prompt,float=htbp,caption={Participant instructions of the formative survey.},label={lst:app:survey-instructions}]
Thank you for taking part in this study.
This study is part of a master's thesis in the MSc programme Information Technologies for the Built Environment at the Technical University of Munich (TUM), Chair of Computing in Civil and Building Engineering.
You will view 30 screenshots of building models (q01.png to q30.png).
In each image, exactly one element is outlined in red.
For each image, you will write one sentence identifying that element in your own words.
\end{lstlisting}

For example, the target of stimulus Q12 is encoded as \texttt{IfcCovering}, but all 15 participants referred to it as a ceiling (Covering row of Figure~\ref{fig:data:survey-naming}), illustrating the distinction between schema terminology and participant language.

\begingroup
\setlength{\parskip}{0pt}

\medskip
\noindent Across all 30 targets, participants used class-only, attributive, egocentric, relational, and ordinal strategies.
\endgroup

\begin{figure}[pos=htbp]
\centering
\begin{minipage}{0.8\textwidth}
\centering
\begin{minipage}[t]{0.5\textwidth}
  \centering
  \includegraphics[width=\linewidth]{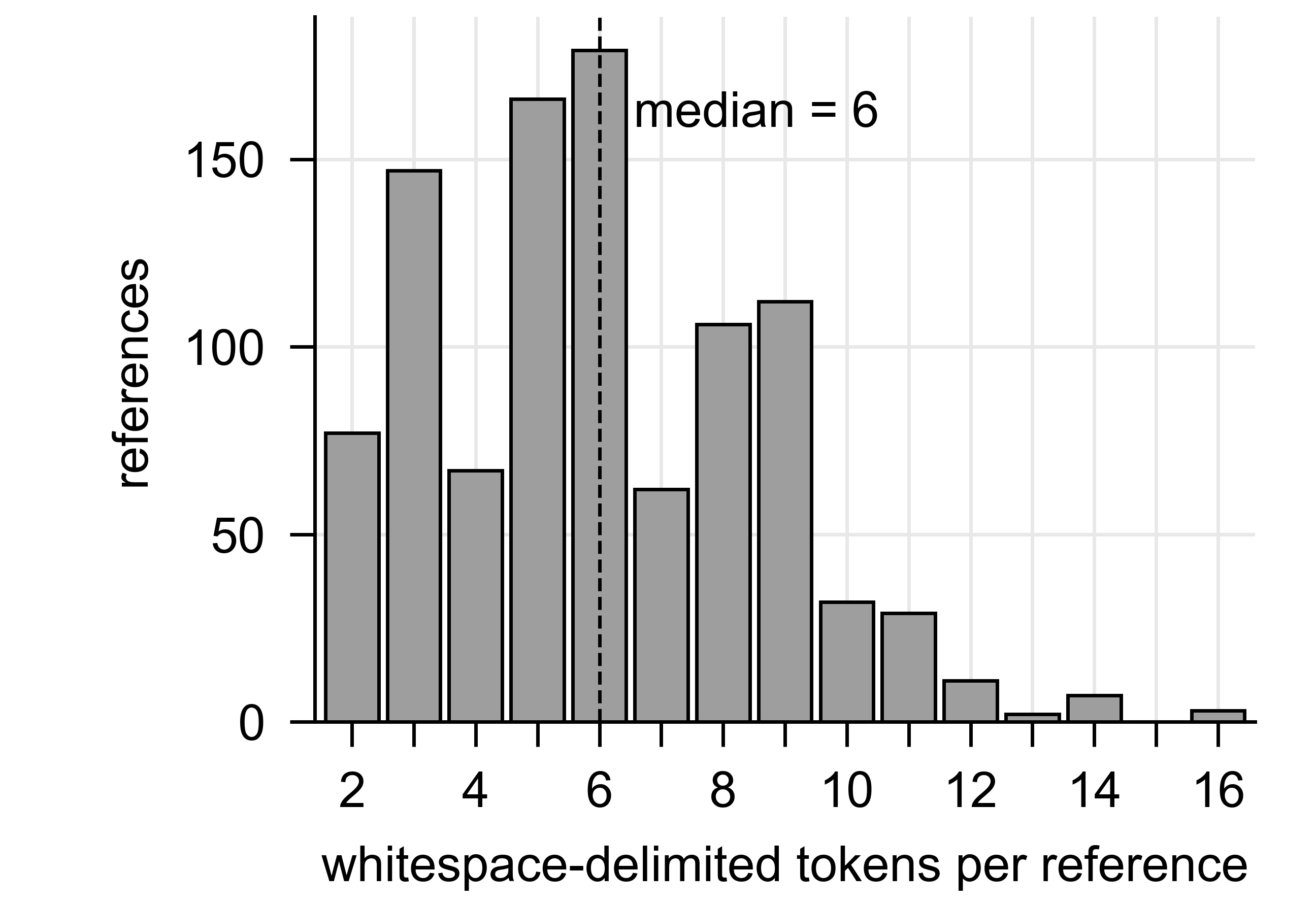}
  \par\smallskip
  {\small (a)}
\end{minipage}\hfill
\begin{minipage}[t]{0.5\textwidth}
  \centering
  \includegraphics[width=\linewidth]{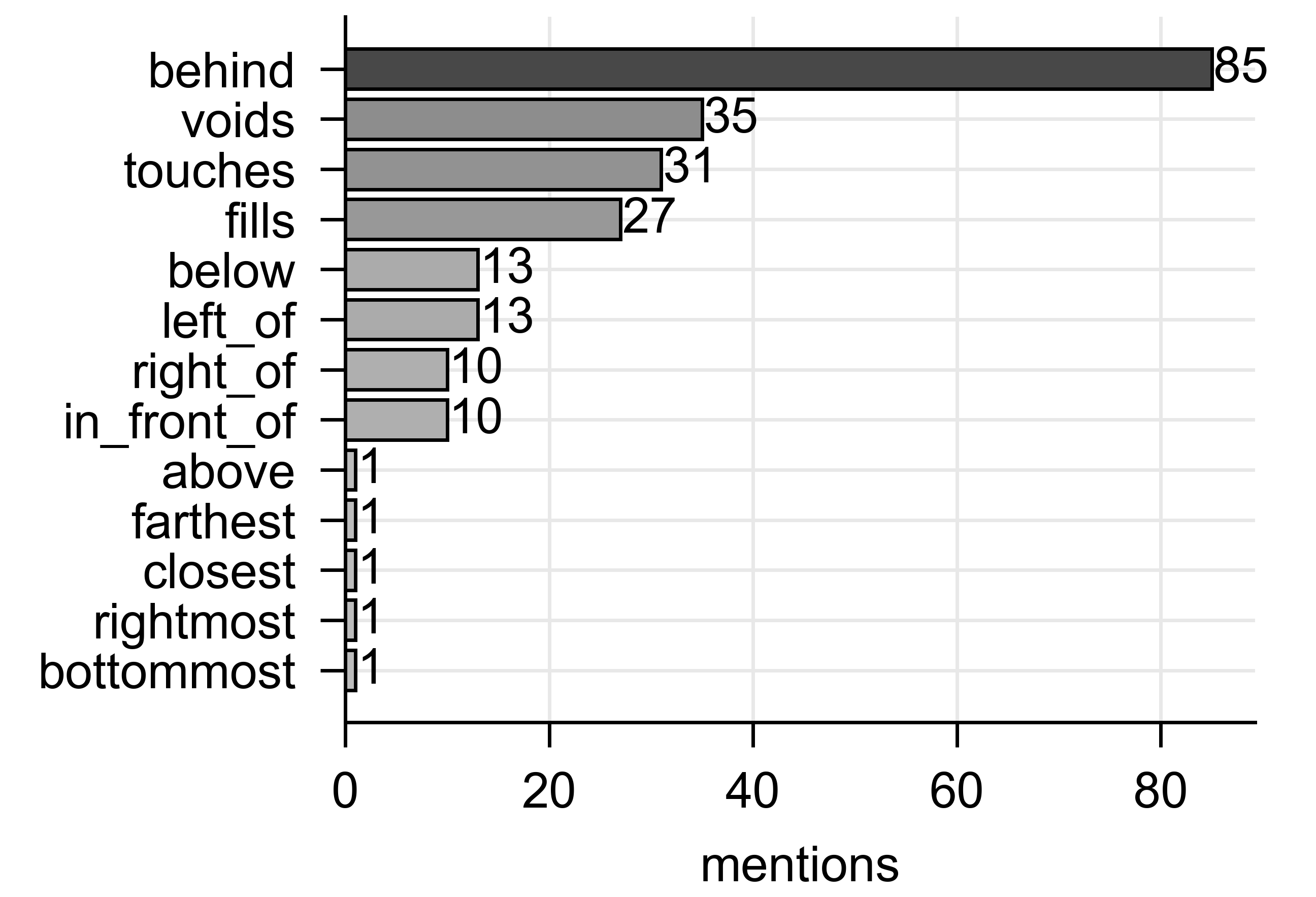}
  \par\smallskip
  {\small (b)}
\end{minipage}
\end{minipage}
\caption{Reference length (a) and gold-program relation-operator use (b).}
\label{fig:data:language}
\end{figure}

The benchmark references themselves are characterized in Figure~\ref{fig:data:language}, which shows their length and relation-operator distributions (Section 4.2 of the main article).

